\documentclass[letterpaper,journal]{IEEEtran}
\usepackage{amsmath,amsfonts}
\usepackage{algorithmic}
\usepackage{algorithm}
\usepackage{array}
\usepackage[caption=false,font=normalsize,labelfont=sf,textfont=sf]{subfig}
\usepackage{textcomp}
\usepackage{stfloats}
\usepackage{url}
\usepackage{verbatim}
\usepackage{graphicx}
\usepackage[nocompress]{cite}
\usepackage{booktabs}
\makeatletter
\def\@IEEEsectpunct{.\ }
\makeatother
\usepackage[hidelinks]{hyperref}
\begin{document}

\title{FoldGI: Folding Iterative Optimization into Feedforward Prediction and Learned Refinement for Fast 2D Gaussian Image Representation}

\author{Yicui~Shi, Wenxuan~Yu, Yuhan~Chen, Ying~Fang, Zhanhua~Zhang, Hao~Sun,\\%
Jie~Li, and Guofa~Li,~\IEEEmembership{Senior Member,~IEEE}%
\thanks{This work was supported by the Science and Technology Research Program of Chongqing Municipal Education Commission \mbox{under Project KJZD-M202602501}, the Fundamental Research Funds for the Central Universities \mbox{under Project 2026CDJZKZCQ-02}, and GAC \mbox{under Project GQJT-2026-1238}. \mbox{\textit{(Corresponding author: Guofa Li.)}}}%
\thanks{Yicui Shi, Wenxuan Yu, Yuhan Chen, Ying Fang, Jie Li, and Guofa Li are with the College of Mechanical and Vehicle Engineering, Chongqing University, Chongqing 400044, China. Guofa Li is also with the Chongqing Metropolitan College of Science and Technology, Chongqing 402167, China (e-mail: yicuishi@cqu.edu.cn; wenxuanyu@cqu.edu.cn; 20240701028@stu.cqu.edu.cn; yingfang@stu.cqu.edu.cn; jieli@cqu.edu.cn; liguofa@cqu.edu.cn).}%
\thanks{Zhanhua Zhang is with Geely Automobile Research Institute (Ningbo) Co., Ltd., Ningbo 315336, China (e-mail: Zhanhua.Zhang1@geely.com).}%
\thanks{Hao Sun is with Guangzhou Automobile Group Co., Ltd., Guangdong 511434, China (e-mail: dr.sunhao@outlook.com).}}

\markboth{IEEE Transactions on Circuits and Systems for Video Technology}%
{Shi \MakeLowercase{\textit{et al.}}: FoldGI: Fast 2D Gaussian Image Representation}

\maketitle

\begin{abstract}
2D Gaussians offer an explicit image representation that is fast to render, but existing methods still need seconds of iterative optimization per image to reach high quality. To address this limitation, we propose FoldGI, which reaches high quality in less than one second by folding the iterative optimization into one feedforward pass followed by a few calls to a learned optimizer. The feedforward pass constructs an initial Gaussian representation by anchoring Gaussians on a regular grid and directly predicting their geometry and color with a fully convolutional network, thereby avoiding the nondifferentiable position sampling used in some existing methods. The initial representation is subsequently refined by the learned optimizer, which jointly updates all Gaussians based on rendering feedback. At each call, the image residual and Gaussian parameter gradients computed from the current rendering are fed into a shared update network that predicts bounded parameter updates. The cost of repeated rendering and gradient computation motivates our optimization folding strategy, which uses a frozen base optimizer trained with many small steps as the teacher and trains the student optimizer to reproduce the effect of multiple teacher steps in a single update. By treating the call index as a token position, we further adapt length extrapolation from large language models, allowing a single model to keep improving beyond the number of calls used in training. Experiments on four benchmark datasets demonstrate that FoldGI achieves the best MS-SSIM and LPIPS on every dataset, with competitive or superior PSNR and substantially shorter reconstruction times than existing methods.
\end{abstract}


\setlength{\textfloatsep}{3pt plus 1pt minus 1pt}
\setlength{\floatsep}{3pt plus 1pt minus 1pt}
\setlength{\intextsep}{3pt plus 1pt minus 1pt}
\setlength{\dbltextfloatsep}{3pt plus 1pt minus 1pt}
\setlength{\dblfloatsep}{3pt plus 1pt minus 1pt}
\setlength{\abovedisplayskip}{2.5pt plus 1pt}
\setlength{\belowdisplayskip}{2.5pt plus 1pt}
\setlength{\abovedisplayshortskip}{0pt plus 1pt}
\setlength{\belowdisplayshortskip}{1pt plus 1pt}
\setlength{\abovecaptionskip}{3pt}

\section{Introduction}
\IEEEPARstart{A}{s} an explicit image representation, 2D Gaussians describe an image with a set of anisotropic Gaussians, each defined by its position, shape, orientation, and color. They capture local structures at various scales and orientations and reconstruct the image efficiently through differentiable rendering, and have therefore attracted growing attention. However, fast rendering does not imply fast construction: reaching high quality typically requires thousands of iterations and several seconds per image~\cite{gaussianimage2024,lig2025,imagegs2025}. For applications that process many images or need representations on demand, this construction cost is a major bottleneck.

\begin{figure}[!t]
\centering
\includegraphics[width=\columnwidth]{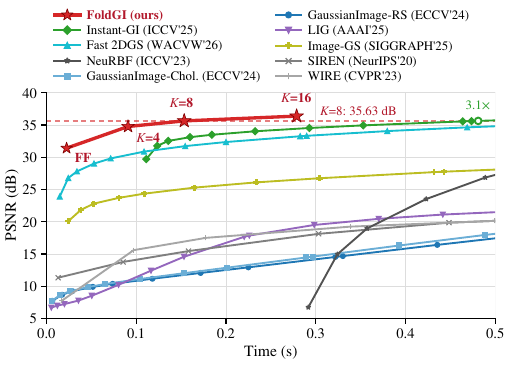}
\caption{PSNR versus reconstruction time on the DIV2K validation set. Our method is shown after feedforward prediction (FF) and after $K=4$, 8, and 16 learned calls. The dashed line marks the PSNR of our method with $K=8$; the open circle marks the time at which a compared method reaches it, relative to ours.}
\label{fig:teaser}
\end{figure}

To shorten construction, recent methods predict the Gaussian parameters directly from the image with a neural network~\cite{instantgi2025,fast2dgs2026,air2026}, which requires only one or a few forward passes. Such predictions are only approximate. Because each pixel is determined jointly by several overlapping Gaussians, small parameter deviations leave visible errors around edges and textures, and these errors can only be corrected using the reconstruction error of the given image. Existing methods either hand the remaining errors back to optimization on each image, which reintroduces many iterations and offsets the speed gain, or add Gaussians to compensate without correcting the existing ones. A better strategy is to keep the feedforward prediction and correct the existing Gaussians directly using the reconstruction error within a few steps.

\IEEEpubidadjcol
With traditional optimizers such as Adam~\cite{kingma2015adam} and Adan~\cite{xie2024adan}, these corrections still take many iterations, because their coordinate-wise update rules do not explicitly model the spatial interactions among Gaussians and can hardly coordinate the corrections of many overlapping Gaussians. Learning to optimize~\cite{l2o2016} keeps the loop of rendering, gradient computation, and parameter update but learns the update rule with a neural network, and has been applied to imaging inverse problems~\cite{adler2017} and to the reconstruction of multiplane images~\cite{deepview2019} and 3D Gaussians~\cite{chen2024g3r,resplat2026}. For 2D Gaussians, we model the refinement as iterative state transitions on an image-aligned grid. On this grid, a learned optimizer reads the states and gradients of all Gaussians and the full residual map in each call, so it can use the neighborhood context to adjust adjacent Gaussians jointly and complete the correction in far fewer steps than a traditional optimizer.

A learned update requires a network forward pass in addition to rendering and gradient computation, so it takes longer than an Adan iteration~\cite{xie2024adan}. This overhead matters little in 3D scene reconstruction because each handcrafted iteration there is itself expensive. On a 2D image a handcrafted iteration is cheap, so the overhead can no longer be ignored. A learned optimizer must therefore outperform traditional optimizers at equal time rather than at an equal number of steps, which poses two problems. First, each call must make a correction worth several handcrafted iterations, yet at inference the optimizer reads the states it has produced itself; if the training states differ from these, errors accumulate from call to call. Second, when the time budget grows, a traditional optimizer simply runs more iterations. A learned optimizer, in contrast, is trained for a fixed number of calls, and its phase condition and step size are tied to that number, so adding calls pushes its inputs outside the training range and lowers the quality.

To address these problems, we propose FoldGI, which folds the iterative optimization of each image into a single feedforward prediction followed by a few calls to a learned optimizer. For the first problem, the optimizer is trained on its own states under reconstruction supervision, and distillation merges several update steps of a teacher into each call. For the second, we treat the call index as a token position and adapt length extrapolation from large language models~\cite{chen2023pi,peng2024yarn}, so that a single model keeps improving beyond the number of calls used in training. As shown in Fig.~\ref{fig:teaser}, FoldGI reaches 35.63~dB on DIV2K in 0.15~s, whereas the fastest baseline, Instant-GI, needs 3.1 times as long to reach this PSNR.

Our main contributions are as follows:
\begin{itemize}
\item We propose a fully convolutional network for feedforward Gaussian prediction to avoid the nondifferentiable position sampling common in existing predictors. The network assigns one Gaussian to each anchor of a regular grid and, combining multiscale context with local detail, regresses the positions, covariances, and colors of all Gaussians jointly in a single forward pass. Its initial representation takes only tens of milliseconds yet rivals several seconds of iterative optimization in quality.
\item We formulate the optimization of 2D Gaussian image representations as an iterative state transition process. To overcome the limitations of conventional coordinate-wise update rules in capturing spatial dependencies among Gaussians, we propose a learned Gaussian optimizer. Conditioned on the input image and rendering residual, the optimizer jointly processes normalized Gaussian states and Gaussian gradients to predict bounded updates to the geometry and color of all Gaussians, facilitating coordinated refinement of overlapping Gaussians and achieving substantial reconstruction improvements over traditional optimizers at equal time.
\item We propose a multi-step refinement distillation strategy to reduce the number of costly learned optimizer calls. By distilling multiple teacher updates from the student's current Gaussian state into a single update under reconstruction supervision, our method enables effective Gaussian parameter refinement with only a few calls.
\end{itemize}

\section{Related Work}

\subsection{Implicit Neural Representations for Images}
Implicit neural representations map spatial coordinates to colors with a coordinate network. To capture fine detail, SIREN~\cite{siren2020} uses periodic activations, Fourier feature mappings~\cite{fourier2020} mitigate the spectral bias of multilayer perceptrons, and WIRE~\cite{wire2023} adopts complex Gabor wavelet activations. To accelerate fitting, Instant-NGP~\cite{instantngp2022} pairs a multiresolution hash encoding with a small network, and NeuRBF~\cite{neurbf2023} combines adaptive radial basis functions with grid features. All of them, however, still fit each image by iterative optimization. Continuous image representations also support pixel-wise harmonization~\cite{chen2024pixelharmonization}.

Another line of work lowers this cost by learning across images. Tancik et al.~\cite{learnedinit2021} meta-learn the initial weights of coordinate networks so that a new signal can be fitted in a few gradient steps, and LIIF~\cite{liif2021} combines local features from an image encoder with continuous coordinates to reconstruct images at arbitrary resolutions. Unlike these implicit representations, our method builds on explicit 2D Gaussians. Each Gaussian affects only a local region, so its parameters can be corrected directly from the local residual.

\subsection{Gaussian Image Representations}
3D Gaussian splatting~\cite{kerbl2023gaussian,bao2025gaussiansurvey} renders novel views in real time from explicit Gaussian primitives through differentiable rasterization, and 2D Gaussian image representations bring this idea to images. GaussianImage~\cite{gaussianimage2024} replaces sorted blending with accumulated summation and renders at over a thousand frames per second. Image-GS~\cite{imagegs2025} allocates Gaussians according to image content and refines them progressively with the reconstruction error. LIG~\cite{lig2025} represents the coarse structure and fine detail of large images with multiple levels of Gaussians. GaussianImage++~\cite{gaussianimagepp2026} introduces distortion-guided densification and context-aware Gaussian filters, and SGI~\cite{sgi2026} organizes Gaussians around multiscale seeds for a more compact representation and faster optimization. These methods still optimize each image for thousands of iterations, which takes several seconds.

Gaussian image representations also support image compression~\cite{zhang2026bridging} and zero-shot dehazing~\cite{chen2026dehazegaussianimage}. For low-light enhancement, 2D Gaussians can represent the image itself~\cite{chen2026llgaussianimage} or provide a continuous illumination prior~\cite{chen2026glfs}.

To lower the construction cost, recent methods predict Gaussian parameters directly from the image with a network. Instant-GI~\cite{instantgi2025} generates initial Gaussians with a generalizable network, adapts their number to the image, and then optimizes them for each image. Fast 2DGS~\cite{fast2dgs2026} decouples a prior on the spatial distribution of Gaussians from attribute regression, quickly predicts an initial representation, and can continue with iterative optimization. AIR~\cite{air2026} adds Gaussians progressively according to the current rendering residual and, during training, distills the results of short optimization runs into the predictor. These methods either leave the remaining errors to iterative optimization or compensate for them with additional Gaussians. Our method instead keeps the number of Gaussians fixed and lets a learned optimizer correct the existing Gaussians within a few calls.

\subsection{Learning to Optimize and Unrolled Refinement}
Learning to optimize parameterizes the update rule as a trainable mapping. Andrychowicz et al.~\cite{l2o2016} predict parameter updates from gradients with a recurrent network, establishing the basic framework of learned optimizers. In imaging, deep unfolding turns an iterative algorithm into a network with a fixed number of layers and trains it end to end, as LISTA~\cite{gregor2010lista} does for fast sparse coding. Adler and {\"O}ktem~\cite{adler2017} combine the current reconstruction with the gradient of the data fidelity term to learn iterative schemes for imaging inverse problems.

For renderable representations, DeepView~\cite{deepview2019} refines a multiplane image iteratively with gradients obtained through rendering, G3R~\cite{chen2024g3r} updates 3D Gaussians iteratively with gradient feedback from differentiable rendering, and ReSplat~\cite{resplat2026} updates 3D Gaussians recurrently from rendering errors without computing Gaussian parameter gradients. Our method also learns from rendering feedback but differs in three ways: it is evaluated against traditional optimizers at equal time, it updates neighboring Gaussians jointly on an anchor grid aligned with the image, and it keeps improving with more calls, whereas G3R runs a fixed number of iterations and ReSplat saturates after a few.

\subsection{Training and Extrapolation of Iterative Models}
An iterative model reads its own outputs at inference, and if it sees only ideal inputs during training, its errors accumulate over the iterations. Scheduled sampling~\cite{bengio2015scheduled} and DAgger~\cite{ross2011dagger} therefore train on the model's own predictions or visited states, and perturbing the training inputs reduces the corresponding exposure bias of diffusion models~\cite{ning2023exposure}. To reduce the number of iterations, progressive distillation~\cite{salimans2022progressive} merges two teacher steps into one student step, and consistency models~\cite{song2023consistency} and MeanFlow~\cite{geng2025meanflow} directly learn transitions over long time intervals. Our training follows both ideas, but each call is supervised directly by the reconstruction error, and the teacher steps start from the states that the student actually reaches, which keeps the distillation targets on the distribution of states seen at inference.

Learned optimizers are usually trained with a fixed unroll length and tend to fail when run for more iterations. Prior work mitigates this with random perturbations and longer training trajectories~\cite{lv2017} and analyzes the bias of short horizons and the instability of truncated unrolls~\cite{metz2019}. Large language models likewise degrade beyond their training length, which is closely tied to their position representation~\cite{press2022alibi}. Position interpolation~\cite{chen2023pi} and YaRN~\cite{peng2024yarn} compress positions beyond the training range back into it and add brief fine-tuning, whereas Self-Extend~\cite{jin2024selfextend} and LM-Infinite~\cite{han2024lminfinite} map or clamp relative positions into the training range without any training. We use the learned optimizer's call index as a position variable for call-count extrapolation.

\section{Proposed Method}\label{sec:method}
\subsection{Representation and Framework Overview}
Given an image $I\in[0,1]^{3\times H\times W}$, we seek an accurate Gaussian representation within a short processing time. The representation is a set $\mathcal G=\{g_i\}_{i=1}^{N}$ of anisotropic 2D Gaussians, where each primitive $g_i=(\mathbf p_i,\boldsymbol\Sigma_i,\mathbf c_i)$ has a center $\mathbf p_i\in\mathbb R^2$, a positive definite covariance $\boldsymbol\Sigma_i\in\mathbb R^{2\times2}$, and a color coefficient $\mathbf c_i\in\mathbb R^3$. Following GaussianImage~\cite{gaussianimage2024}, we render the image $\widehat I=\mathcal R(\mathcal G)$ by accumulating the Gaussian contributions as
\begin{equation}
\begin{aligned}
\widehat I(\mathbf x)&=\sum_{i=1}^{N}\mathbf c_i\,w_i(\mathbf x),\\
w_i(\mathbf x)&=\exp\!\left[-\tfrac12(\mathbf x-\mathbf p_i)^\top
\boldsymbol\Sigma_i^{-1}(\mathbf x-\mathbf p_i)\right].
\end{aligned}
\label{eq:gaussian_render}
\end{equation}\leavevmode\space
All primitives lie on the image plane, so rendering needs no depth ordering, and the unrestricted real-valued colors let the accumulated contributions describe the target image.

\begin{figure*}[!t]
\centering
\includegraphics[width=\textwidth]{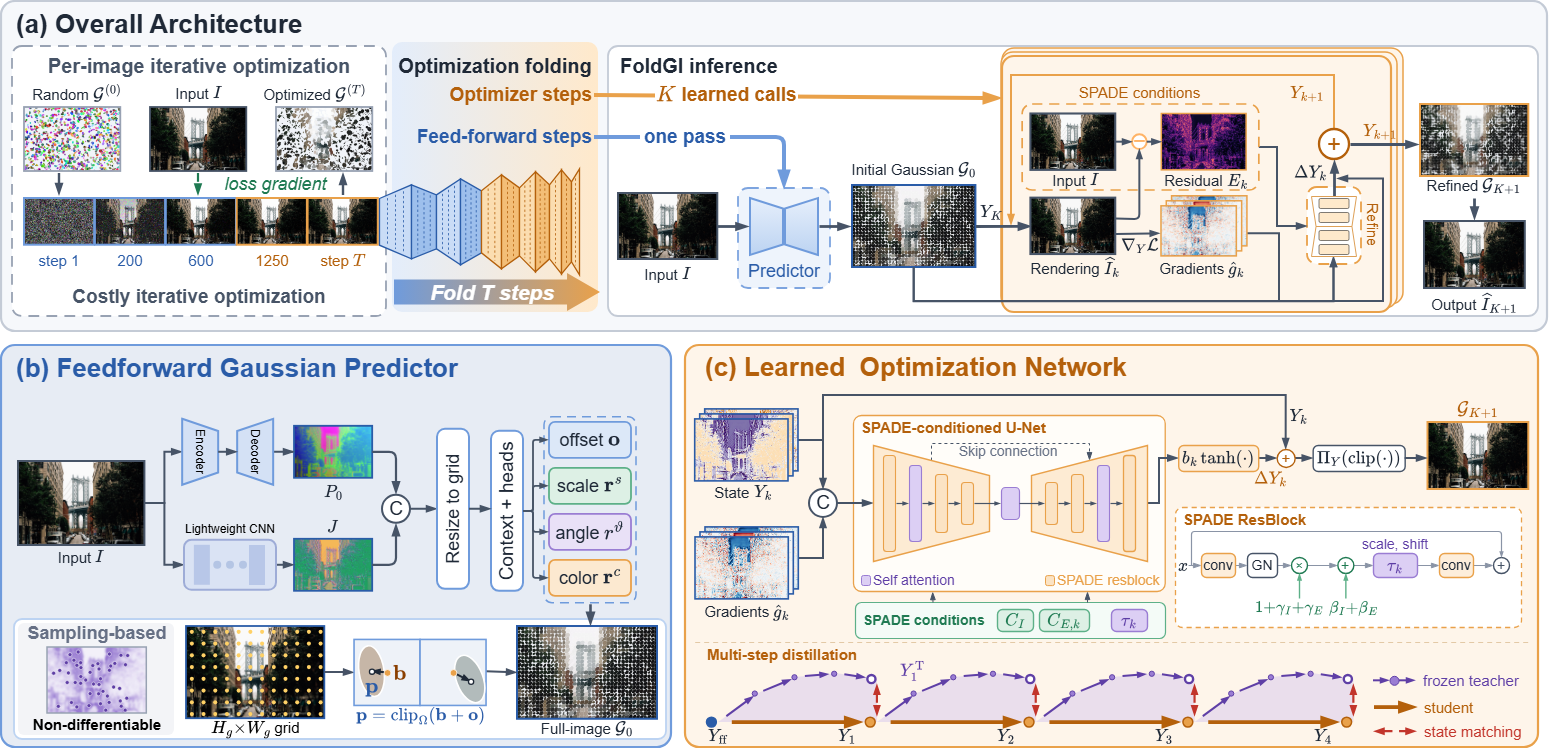}
\caption{Overview of the proposed FoldGI framework. (a) FoldGI folds costly per-image iterative optimization into a single feedforward prediction followed by \(K\) learned refinement calls. (b) The feedforward Gaussian predictor integrates multiscale and local features to directly predict a full-image 2D Gaussian representation via differentiable grid-based parameterization, avoiding nondifferentiable sampling. (c) The learned optimization network employs a SPADE-conditioned U-Net to predict bounded Gaussian parameter updates from the current state and normalized gradients. Multi-step distillation further transfers multiple teacher optimization steps into a single student update.}
\label{fig:method_overview}
\end{figure*}

FoldGI combines feedforward prediction with learned optimization. A predictor $P_\phi$ produces an initial representation $\mathcal G_0=P_\phi(I)$, which is converted to a normalized state $Y_0=\mathcal T(\mathcal G_0)$. The learned optimizer then makes $K$ calls. For call $k$, the phase $\tau_k\in[0,1)$ tracks progress and the bound $b_k>0$ limits the correction, giving
\begin{equation}
\begin{aligned}
Y_{k+1}&=\mathcal U_\theta(Y_k,I;\tau_k,b_k),\qquad k=0,\dots,K-1,\\
\widehat I_K&=\mathcal R\bigl(\mathcal T^{-1}(Y_K)\bigr).
\end{aligned}
\label{eq:framework}
\end{equation}
We call $\mathcal S_K=\{(\tau_k,b_k)\}_{k=0}^{K-1}$ the call schedule. The optimizer is trained with $K_0=4$ calls, $\tau_k=k/4$, and $b_k=1/2$, and Section~\ref{sec:extrapolation} gives the schedule for $K>K_0$. At inference, both networks are fixed and only the Gaussian state changes across calls, so one set of weights serves every $K$ within the time budget. Fig.~\ref{fig:method_overview} shows the framework and both networks.

\subsection{Feedforward Gaussian Prediction}
The predictor must accommodate images of different sizes, so we use a fully convolutional backbone rather than a Transformer. Local filters with shared weights process any spatial size while preserving the image layout needed to regress Gaussian parameters. Training on crops of $256\times256$, $512\times512$, and $800\times800$ pixels, together with multiscale feature fusion, encourages consistent quality across input resolutions.

\subsubsection{Multiscale context and local features}
A ConvNeXt V2 backbone~\cite{convnextv2_2023} extracts four feature maps $\{E_\ell\}_{\ell=0}^{3}$ at strides $4$, $8$, $16$, and $32$. An FPN decoder~\cite{fpn_2017} propagates coarse context to finer resolutions through upsampling and lateral connections, so its finest output $P_0$ aggregates the complete hierarchy. A shallow CNN extracts local features $J$ from the input to supply fine cues that repeated downsampling may weaken. We align $J$ with $P_0$, concatenate the two maps, and resize the result to the Gaussian grid,
\begin{equation}
F=\operatorname{Resize}_{H_g,W_g}\!\left([P_0;J]\right),
\qquad Z=\mathcal H_{\mathrm{ctx}}(F),
\label{eq:feature_fusion}
\end{equation}
where $[\cdot;\cdot]$ denotes channel concatenation and the context module $\mathcal H_{\mathrm{ctx}}$ applies a $5\times5$ depthwise convolution followed by shared convolutional transformations. Gaussian geometry and color are regressed from $Z$. Multiscale processing thus stays inside the feature extractor, and the predictor outputs a single grid of Gaussians.

\subsubsection{Gaussian parameter prediction}
The primitives lie on a regular anchor grid with stride $s=3$, whose size and number of Gaussians are
\begin{equation}
H_g=\lfloor H/s\rfloor,\quad W_g=\lfloor W/s\rfloor,
\quad N=H_gW_g.
\label{eq:gaussian_grid}
\end{equation}
The anchor of row $u$ and column $v$ is $\mathbf b_{u,v}=s(v+\tfrac12,u+\tfrac12)^\top$. The regression module predicts a center offset $\mathbf o_{u,v}$, raw axis scales $\mathbf r^s_{u,v}$, an angle $r^\vartheta_{u,v}$, and a color vector $\mathbf r^c_{u,v}$, which give the physical parameters
\begin{equation}
\begin{aligned}
\mathbf p_{u,v}&=\operatorname{clip}_{\Omega}(\mathbf b_{u,v}+\mathbf o_{u,v}),\\
\mathbf s_{u,v}&=\max\!\left(s_{\min},s_0\operatorname{softplus}(\mathbf r^s_{u,v}+b_s)\right),\\
\vartheta_{u,v}&=r^\vartheta_{u,v},\qquad
\mathbf c_{u,v}=\mathbf r^c_{u,v},
\end{aligned}
\label{eq:physical_prediction}
\end{equation}
where $\Omega$ is the image canvas, $s_0=2$, $b_s=0.5$, and $s_{\min}=0.01$. The scale transformation keeps the ellipse axes positive, while the centers may move beyond their anchor cells. The covariance is
\begin{equation}
\boldsymbol\Sigma_i=R(\vartheta_i)
\operatorname{diag}(s_{x,i}^2,s_{y,i}^2)R(\vartheta_i)^\top.
\label{eq:rotation_scale}
\end{equation}
A $512\times512$ image thus yields a $170\times170$ grid of $28{,}900$ primitives, whose regular layout suits the subsequent convolutional updates.

The predictor is trained before the learned optimizer, with the principal reconstruction term
\begin{equation}
\mathcal L_{\mathrm{pred,rec}}=0.8\frac{\|\widehat I_0-I\|_1}{3HW}
+0.2\left[1-\operatorname{MS\mbox{-}SSIM}(\widehat I_0,I)\right].
\label{eq:predictor_reconstruction}
\end{equation}
It is then frozen and provides the starting point of all refinement training.

\subsection{Canonical Gaussian State for Refinement}
Updating axis scales and rotation directly admits redundant descriptions of the same covariance. Exchanging the two axes and adjusting the angle leaves the ellipse unchanged, and the angle becomes ambiguous near isotropy. We therefore describe the geometry by normalized offsets, logarithmic size, and an anisotropy vector. For each Gaussian, let
\begin{equation}
\begin{aligned}
d_x&=o_x/s,\qquad d_y=o_y/s,\\
m&=\tfrac12(s_x^2+s_y^2),\qquad \ell=\log(m/m_0),\\
q&=\frac{s_x^2-s_y^2}{s_x^2+s_y^2},\qquad m_0=s^2,\\
(a_x,a_y)&=q(\cos2\vartheta,\sin2\vartheta),
\end{aligned}
\label{eq:canonical_geometry}
\end{equation}
which gives the eight-dimensional state
\begin{equation}
Q_i=(d_x,d_y,\ell,a_x,a_y,c_r,c_g,c_b)^\top
\label{eq:canonical_state}
\end{equation}
and the covariance
\begin{equation}
\boldsymbol\Sigma=m
\begin{bmatrix}1+a_x&a_y\\a_y&1-a_x\end{bmatrix}.
\label{eq:canonical_covariance}
\end{equation}
The anisotropy vector vanishes for isotropic Gaussians, which avoids a poorly defined angle. Arranging the states on the anchor grid gives $Q\in\mathbb R^{8\times H_g\times W_g}$. Let $Y_k=\mathcal T(\mathcal G_k)$ be the normalized state supplied to the network. For Gaussian $i$ at step $k$, the map acts on its center $\mathbf p$, covariance $\boldsymbol\Sigma$, and color $\mathbf c$ as
\begin{equation}
\begin{aligned}
Y_{k,i} &= (Q_{k,i}-\boldsymbol\mu)\oslash\boldsymbol\sigma,\\
Q_{k,i} &= \Bigl(\tfrac{p_x-b_x}{s},\,\tfrac{p_y-b_y}{s},\,
\log\tfrac{m}{m_0},\\
&\qquad\tfrac{\Sigma_{xx}-\Sigma_{yy}}{2m},\,
\tfrac{\Sigma_{xy}}{m},\,c_r,\,c_g,\,c_b\Bigr)^\top,
\end{aligned}
\label{eq:state_normalization}
\end{equation}
where $\mathbf b$ is the anchor of Gaussian $i$ and $m=\tfrac12\operatorname{tr}(\boldsymbol\Sigma)$. The trained optimizer stores the fixed channel statistics $\boldsymbol\mu$ and $\boldsymbol\sigma$ to put its inputs on comparable scales. The inverse mapping recovers physical parameters for rendering.

\subsection{\texorpdfstring{Learned Gaussian Optimization}{Learned Gaussian Optimization}}
\subsubsection{\texorpdfstring{State transitions in Gaussian optimization}{State transitions in Gaussian optimization}}
Gaussian optimization minimizes the mean squared error $\mathcal L(\mathcal G)$ between the rendering $\mathcal R(\mathcal G)$ and the target image $I$. At step $k$, we stack all Gaussian position, shape, and color parameters into a state vector $\mathcal G_k$. We write refinement as the iterative state transition
\begin{equation}
\mathcal G_{k+1}=\mathcal G_k+D_k,\qquad
D_k=\mathcal A_{\omega}(\mathcal G_k,\mathcal F_k),
\label{eq:unified_rule}
\end{equation}
where $D_k$ is the applied state increment, $\mathcal F_k$ contains the feedback and conditioning inputs at step $k$, and $\omega$ denotes the parameters of the update rule.

Adam~\cite{kingma2015adam} computes coordinate-wise updates using exponential moving averages of gradients and squared gradients. In the common state $\mathcal G_k$, the update rule acts independently on each Gaussian block,
\begin{equation}
D_{k,i}=\mathcal A_{\omega_{\mathrm A},i}(\mathcal G_{k,i},\mathcal F_{k,i}),
\label{eq:coordinate_rule}
\end{equation}
where $i$ indexes Gaussians, $D_{k,i}$ is the increment for Gaussian $i$, and $\mathcal A_{\omega_{\mathrm A},i}$ is the output block of the update operator. The feedback $\mathcal F_{k,i}$ contains that Gaussian's gradient history and optimizer state, and $\omega_{\mathrm A}$ denotes fixed hyperparameters.

The rendering sum in \eqref{eq:gaussian_render} combines the contributions of overlapping Gaussians at the same pixels. This yields nonzero Hessian blocks between their color parameters. Let $\nabla_i\mathcal L$ and $H_{k,ij}$ denote the gradient and Hessian blocks of $\mathcal L$ evaluated at $\mathcal G_k$. The one-step loss decrease $\delta_k=\mathcal L(\mathcal G_k)-\mathcal L(\mathcal G_{k+1})$ has the second-order approximation
\begin{equation}
\begin{aligned}
\delta_k&\approx-\sum_i(\nabla_i\mathcal L)^\top D_{k,i}
-\tfrac12\sum_i D_{k,i}^\top H_{k,ii}D_{k,i}\\
&\quad-\tfrac12\sum_{i\ne j}D_{k,i}^\top H_{k,ij}D_{k,j}.
\end{aligned}
\label{eq:step_decrease}
\end{equation}
The third term couples the increments $D_{k,i}$ and $D_{k,j}$ of overlapping Gaussians. With fixed geometry, aligned color corrections add in the overlap and offset part of the first-order loss decrease. Adam updates each coordinate from its own gradient history, so it can respond to the combined effect only through gradients from subsequent renderings.

We replace $\mathcal A_{\omega_{\mathrm A}}$ in \eqref{eq:unified_rule} with a learned operator $\mathcal A_{\theta^\star}$. It uses the state $Y_k$ in \eqref{eq:state_normalization} and the feedback $\mathcal F_k=(\widehat g_k,E_k,I,\tau_k,b_k)$, where $\widehat g_k$ is the normalized reconstruction gradient with respect to $Y_k$. The applied increment is
\begin{equation}
\begin{aligned}
D_k&=\mathcal A_{\theta^\star}(\mathcal G_k,\mathcal F_k)\\
&=\mathcal T^{-1}\!\left[\mathcal P\!\left(Y_k+f_{\theta^\star}(Y_k,\mathcal F_k)\right)\right]
-\mathcal G_k.
\end{aligned}
\label{eq:joint_update}
\end{equation}
The network $f_{\theta^\star}$ predicts the joint correction. After $\mathcal P$ clips and projects the corrected state as in \eqref{eq:bounded_update}, $\mathcal T^{-1}$ decodes it into updated Gaussian parameters. Subtracting $\mathcal G_k$ gives the increment in \eqref{eq:unified_rule}. The network uses neighboring Gaussian states and gradients, and the post-update reconstruction loss supervises the combined effect of their corrections. With $\theta^\star$ fixed at inference, one forward pass can coordinate the directions and magnitudes of updates to overlapping Gaussians.

\subsubsection{\texorpdfstring{Residuals and Gaussian parameter gradients}{Residuals and Gaussian parameter gradients}}
At call $k$, we decode and render $Y_k$ to obtain $\widehat I_k$. The residual, the reconstruction objective, and the state gradient are
\begin{equation}
E_k=I-\widehat I_k,\qquad
\mathcal L_{\mathrm{rec}}(Y_k,I)=\frac{\|\widehat I_k-I\|_2^2}{3HW},
\label{eq:feedback_loss}
\end{equation}
\begin{equation}
g_k=\nabla_{Y_k}\mathcal L_{\mathrm{rec}}(Y_k,I).
\label{eq:state_gradient}
\end{equation}
Residuals locate spatial discrepancies, while Gaussian parameter gradients relate them to changes of the current Gaussians. Together they let the update network distinguish errors that look alike in image space but require different geometric or color corrections.

\subsubsection{Gradient feature construction}
Gradient magnitudes differ widely across parameter channels and can be numerically small. We scale the gradient by $c_g=10^6$ and normalize each channel by its spatial root mean square,
\begin{equation}
\widetilde g_k=c_gg_k,\qquad
r_{k,c}=\sqrt{\frac{\sum_{u,v}\widetilde g_{k,c,u,v}^{\,2}}{H_gW_g}+\epsilon},
\label{eq:gradient_rms}
\end{equation}
\begin{equation}
\widehat g_{k,c,u,v}=\frac{\widetilde g_{k,c,u,v}}{r_{k,c}+\epsilon},
\label{eq:gradient_features}
\end{equation}
with $\epsilon=10^{-8}$. This balances the channel scales while preserving spatial variation. The network input is
\begin{equation}
X_k=[Y_k;\widehat g_k]\in\mathbb R^{16\times H_g\times W_g}.
\label{eq:update_input}
\end{equation}
Supplying the removed logarithmic magnitudes as eight extra channels did not improve the result in our experiments, so the input contains only the state and the normalized gradients.

\subsubsection{Spatially conditioned update network}
Two independent CNN encoders extract 16-channel conditions at the image resolution from the input image and the current residual,
\begin{equation}
C_I=\Phi_I(I),\qquad C_{E,k}=\Phi_E(E_k).
\label{eq:image_conditions}
\end{equation}
A U-Net processes $X_k$ and injects both conditions through spatially adaptive normalization (SPADE)~\cite{spade_2019}. The conditions are resized to each hidden resolution and mapped to spatial scale and shift parameters, so a hidden feature $h$ becomes
\begin{equation}
h'=\operatorname{Norm}(h)\odot(1+\gamma_I+\gamma_E)+\beta_I+\beta_E.
\label{eq:spatial_modulation}
\end{equation}
The phase $\tau_k$, multiplied by $1000$, passes through a sinusoidal embedding and an MLP, whose scale and shift further modulate each residual block to convey refinement progress. The update field is
\begin{equation}
u_k=U_\theta(X_k,\tau_k,C_I,C_{E,k})\in\mathbb R^{8\times H_g\times W_g}.
\label{eq:update_network}
\end{equation}
The U-Net has four feature scales with widths $64$, $128$, $128$, and $256$, skip connections between corresponding resolutions, and attention modules. We pad the Gaussian grid to multiples of eight and crop the output to the original size.

\subsubsection{Bounded joint parameter updates}
The network output passes through a hyperbolic tangent and is scaled by the step bound of the current call,
\begin{equation}
\begin{aligned}
\Delta Y_k&=b_k\tanh(u_k),\\
Y_{k+1}&=\Pi_Y\!\left(\operatorname{clip}(Y_k+\Delta Y_k,-8,8)\right).
\end{aligned}
\label{eq:bounded_update}
\end{equation}
Each component of the correction is thus bounded by $b_k$ in the normalized state space before clipping and projection. The operator $\Pi_Y$ denormalizes the state, projects $(a_x,a_y)$ onto the disk of radius $1-10^{-4}$ to keep the covariance positive definite, and normalizes the result again. The same network is used in all calls. Its eight output channels jointly adjust position, covariance, and color, the primitive identities and grid organization stay fixed, and the rendering feedback is recomputed in every call.

\subsection{Self-Rollout Training}\label{sec:self_rollout}
Each call involves a rendering pass, a backward pass, and a network forward pass, so every call must make a substantial correction. At inference, each call also reads a state produced by the optimizer's own previous calls, and errors accumulate from call to call unless training covers such states. We therefore prescribe neither a path nor a target velocity for the states. We unroll the optimizer on its own states, supervise each call by the reconstruction error after it, and build on this to distill multi-step transitions into single calls. We refer to this scheme as self-rollout training.

\subsubsection{Training on self-generated states}\label{sec:self_states}
Starting from the feedforward state $Y_0=Y_{\mathrm{ff}}$, we apply all calls with the inference update rule, so each call receives the actual output of the previous one. This stage trains a base optimizer with $K=8$, $\tau_k=k/8$, and $b_k=1/8$ by minimizing
\begin{equation}
\begin{alignedat}{2}
\mathcal J_{\mathrm{base}}(\theta)
&=\frac1K\sum_{k=0}^{K-1}\Bigl[
&&\frac{\mathcal L_{\mathrm{rec}}(Y_{k+1},I)}{\mathcal L_{\mathrm{rec}}(Y_{\mathrm{ff}},I)}\\[-5pt]
&&&{}+\lambda_\Delta\operatorname{mean}(\Delta Y_k^2)\Bigr],
\end{alignedat}
\label{eq:unrolled_objective}
\end{equation}
where $\lambda_\Delta=10^{-4}$. Normalizing by the error of the feedforward prediction makes the loss scale comparable across images. We detach the state passed to the next call and do not differentiate through the renderer gradient or the residual used as feedback, so each call is supervised only by its own reconstruction error. With $Y_k$ fixed, minimizing $\mathcal L_{\mathrm{rec}}(Y_{k+1},I)$ maximizes the decrease $\delta$ in \eqref{eq:step_decrease} achieved by the call. Detaching avoids second-order derivatives of the renderer and keeps training memory independent of the number of calls.

\subsubsection{Multi-step transition distillation}\label{sec:distill}
To reduce the number of calls, we use the frozen base optimizer as a teacher and distill its multi-step transitions into single calls of a student, in two stages. In the first stage, the teacher follows the 8-step base schedule, and the student makes four calls, each covering two teacher steps, with $\tau_k=k/4$ and $b_k=1/4$. In the second stage, the teacher follows the 8-step schedule cycled twice, that is, 16 steps, and the student, initialized from the first stage, makes four calls covering four teacher steps each, with $\tau_k=k/4$ and $b_k=1/2$. The target $Y^{\mathrm T}_{k+1}$ of the $k$th call is obtained by running the corresponding teacher steps from the state $Y_k$ actually reached by the student, so the student always trains on its own rollout. The loss of each call is
\begin{equation}
\ell_k=\frac{\mathcal L_{\mathrm{rec}}(Y_{k+1},I)}{\mathcal L_{\mathrm{rec}}(Y_{\mathrm{ff}},I)}
+\lambda\operatorname{mean}\!\left[\left(\frac{Y_{k+1}-Y_{k+1}^{\mathrm T}}{\mathbf s}\right)^{2}\right],
\label{eq:distill_objective}
\end{equation}
where $\mathbf s$ is the channelwise root mean square of the teacher displacement over one segment. The weight $\lambda$ is held at $0.2$ and then decreased linearly to zero, which shifts the student from imitating the teacher to improving reconstruction quality. The teacher is not needed at inference.

\subsection{Call-Count Extrapolation}\label{sec:extrapolation}
The distilled optimizer is trained with four calls, and its phases and step bounds are tied to this schedule. Simply repeating the schedule would give the fifth call $\tau=0$ and $b=1/2$, and the network would then modify a nearly converged state with the large early step bound, which collapses the quality. This resembles the out-of-range positions that large language models encounter beyond their training length, with the call index playing the role of the token position. We therefore adapt ideas from length extrapolation at both inference and training.

\subsubsection{Phase clamping and step-bound decay}
Following the common practice in length extrapolation of mapping out-of-range positions back into the training range, for calls $k\ge K_0$ we set
\begin{equation}
\tau_k=\tau_{K_0-1},\qquad
b_k=\frac{b_{K_0-1}}{2\sqrt{k-K_0+1}}.
\label{eq:extrapolation_schedule}
\end{equation}
Clamping feeds the network only phase values seen during training and keeps it in its late-refinement mode, while the decay limits the extra calls to fine corrections that preserve the existing result. Under the square-root decay, the cumulative step bound $\sum_k b_k$ grows as $\sqrt K$, so the extra calls keep advancing the state. A harmonic decay grows it only as $\log K$, which limits their progress and lowers the PSNR on DIV2K by 0.40~dB at $K=32$ (Table~\ref{tab:abl_extra}). For $K\le K_0$, the schedule and the original four-call results are unchanged.

\subsubsection{Random-length fine-tuning}
Clamping and decay prevent the collapse without any training. However, the phase $\tau_{K_0-1}$ is used only once per rollout during training, whereas extrapolation applies it many times in succession to states closer to convergence. Following the brief long-sequence fine-tuning used in length extrapolation, we start from the distilled student, sample $K$ for each training image uniformly from $\{4,8,16\}$, unroll the extrapolated schedule on the optimizer's own states, and minimize
\begin{equation}
\mathcal J_{\mathrm{len}}(\theta)=\frac1K\sum_{k=1}^{K}
\frac{\mathcal L_{\mathrm{rec}}(Y_k,I)}{\mathcal L_{\mathrm{rec}}(Y_{\mathrm{ff}},I)}.
\label{eq:length_objective}
\end{equation}
This stage requires no teacher. Samples with $K=4$ preserve the original performance, and longer samples teach the network to keep improving under the extrapolated schedule, so a single set of weights serves any number of calls chosen by the time budget.

\section{Experiments}\label{sec:exp}
\begin{figure*}[!t]
\centering
\includegraphics[width=0.9\textwidth]{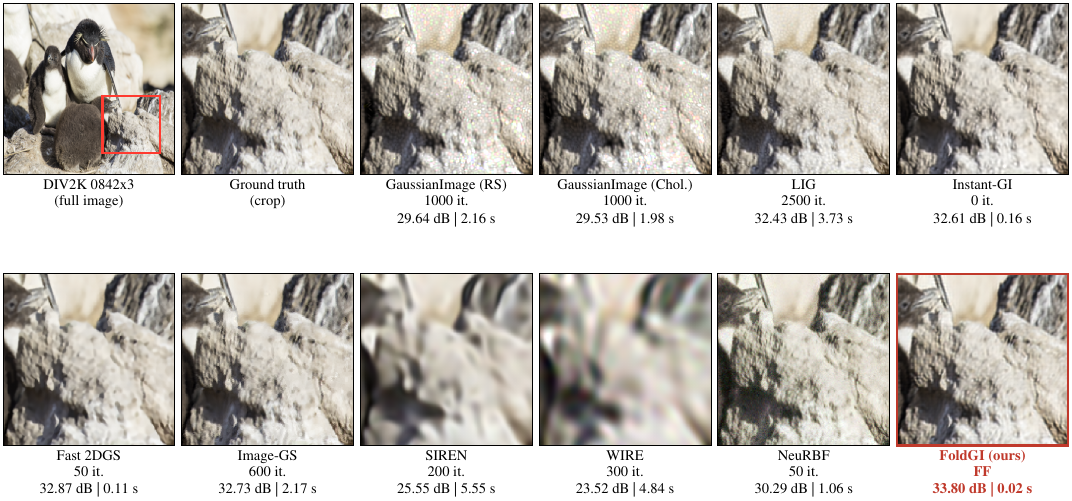}
\caption{Qualitative comparison of feedforward initialization on the DIV2K validation set resized to $512\times512$. Below each crop are the number of iterations, the PSNR of this image, and the time.}
\label{fig:qual_ff}
\end{figure*}
\subsection{Experimental Setup}\label{sec:setup}

\paragraph{Datasets and evaluation metrics}
Both the feedforward predictor and the learned optimizer are trained on the DIV2K training set~\cite{div2k2017}, including the original images and their bicubically downsampled $\times2$, $\times3$, and $\times4$ versions. We evaluate on four datasets: the $\times3$ version of the DIV2K validation set (100 images), Kodak~\cite{kodak1999} (24 images, $768\times512$), the CLIC2022 validation set~\cite{clic2022} (30 images, 2048 pixels on the long side), and Tecnick~\cite{tecnick2014} (100 images, $1200\times1200$). The feedforward comparison resizes the DIV2K validation images to $512\times512$, and the final-quality comparison uses the original resolution of each dataset. We report PSNR, MS-SSIM~\cite{msssim2003}, and LPIPS~\cite{lpips2018} with the AlexNet backbone, together with the number of Gaussians and the reconstruction time per image.

\paragraph{Compared methods}
We compare with the per-image optimized Gaussian representations GaussianImage~\cite{gaussianimage2024} (with the RS and Cholesky parameterizations), LIG~\cite{lig2025}, and Image-GS~\cite{imagegs2025}; Instant-GI~\cite{instantgi2025} and Fast 2DGS~\cite{fast2dgs2026}, which initialize Gaussians by network prediction; and the implicit neural representations SIREN~\cite{siren2020}, WIRE~\cite{wire2023}, and NeuRBF~\cite{neurbf2023}. All methods use their official code and default settings. Except for Instant-GI, which allocates Gaussians adaptively and keeps its original number, the Gaussian-based methods use about the same number of Gaussians as our method for each image, differing by at most 3.1\% on average over a dataset. Image-GS starts from half of the target number of Gaussians and adds the rest in four error-guided steps. So that it reaches the target count within the limited iterations, we move its official addition steps earlier in proportion, completing them at iteration 400 in the feedforward comparison and at iteration 1000 in the final-quality comparison.

\paragraph{Implementation details}
Our method is implemented with PyTorch~\cite{pytorch2019} 2.6 and CUDA 12.4. The feedforward predictor uses a ConvNeXt V2-Small encoder~\cite{convnextv2_2023} and an FPN decoder~\cite{fpn_2017} and predicts one Gaussian per anchor on a stride-3 anchor grid, with 79.9M parameters in total. The learned optimizer is a spatially conditioned UNet with 64 base channels, whose network calls are executed with CUDA Graphs at inference. Images with a side longer than 800 pixels are partitioned along that side into the fewest overlapping tiles of equal length, each at most 800 pixels long and overlapping its neighbors by at least 24 pixels; the DIV2K and Kodak images are therefore processed as a whole. Each tile undergoes feedforward prediction and learned optimization independently, and the tiles are processed in parallel on two GPUs. To ensure a fair evaluation, all methods are accelerated and evaluated on the same two NVIDIA RTX 4090 D GPUs, which are also used for training.

\paragraph{Training details}
All training stages use AdamW~\cite{adamw2019} with a weight decay of $10^{-4}$ and clip the gradient norm at 1.0. The feedforward predictor is trained in two stages, both with data parallelism on two GPUs. The first stage trains from random initialization for 1500 epochs with the loss $0.8L_1+0.2(1-\text{MS-SSIM})$ and a cosine-annealed learning rate of $10^{-4}$. Each epoch draws 800 random $256\times256$, 400 random $512\times512$, and 200 random $800\times800$ crops from the original DIV2K training images, with gradients accumulated over 8 steps. The second stage fine-tunes the predictor with the mean squared error for 300 epochs, adding the $\times2$, $\times3$, and $\times4$ versions with D4 flip-and-rotation augmentation, at a peak learning rate of $10^{-5}$ with warm-up and cosine decay.

The learned optimizer is trained from random initialization in the order of Sections~\ref{sec:self_rollout} and~\ref{sec:extrapolation}, with the feedforward predictor kept frozen. Every stage uses a global batch of 20 random crops on two GPUs. The height and width of each crop are drawn independently from 256 to 800 pixels in steps of 8, and the crop is taken from a DIV2K training image or one of its downsampled versions with random flips and rotations. The base optimizer is trained for 6000 updates, with the learning rate decaying from $10^{-4}$ to $5\times10^{-6}$ under a cosine schedule after a warm-up of 200 updates; an exponential moving average of its parameters with a decay of 0.999 is used for evaluation. Each of the two distillation stages runs for 600 updates with the learning rate decaying from $2\times10^{-5}$ to $2\times10^{-6}$, and the weight of the state term is held at 0.2 for the first 100 updates and reaches zero at update 500. Random-length fine-tuning runs for 3000 updates with the learning rate decaying from $2\times10^{-5}$ to $2\times10^{-6}$. Checkpoints are selected by the PSNR on 20 DIV2K training images held out from training, each cropped to six sizes.

\begin{figure*}[!t]
\centering
\captionsetup[subfloat]{font=footnotesize,labelfont=rm,textfont=rm}
\subfloat[DIV2K]{\includegraphics[width=0.9\textwidth]{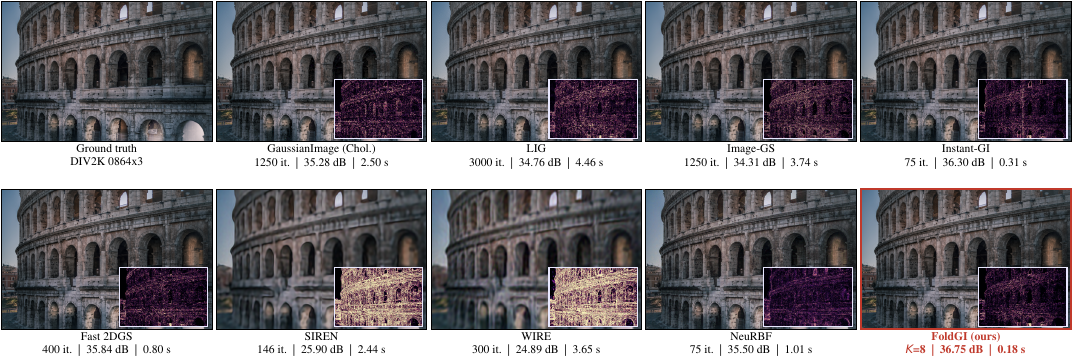}\label{fig:qual_div2k}}\\[2pt]
\subfloat[KODAK]{\includegraphics[width=0.9\textwidth]{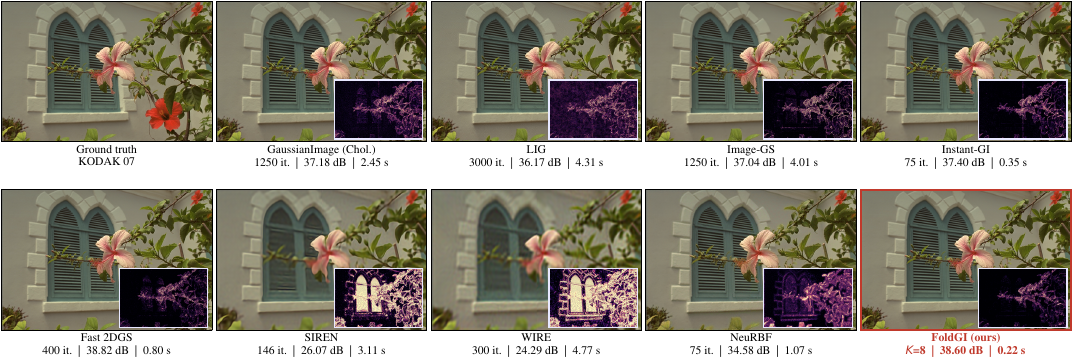}\label{fig:qual_kodak}}
\caption{Qualitative comparison of final reconstruction quality on (a) DIV2K and (b) KODAK at original resolution. Each panel shows the full reconstruction with its absolute error map (mean over RGB) at the bottom right. Brighter colors indicate larger errors; in each subfigure, the color scale runs linearly from the lowest to the highest mean absolute error among the shown methods. Ours uses $K=8$ calls. Below each panel are the number of iterations, the PSNR of this image, and the time.}
\label{fig:qual_final_a}
\end{figure*}
\begin{figure*}[!t]
\centering
\captionsetup[subfloat]{font=footnotesize,labelfont=rm,textfont=rm}
\subfloat[CLIC2022]{\includegraphics[width=0.9\textwidth]{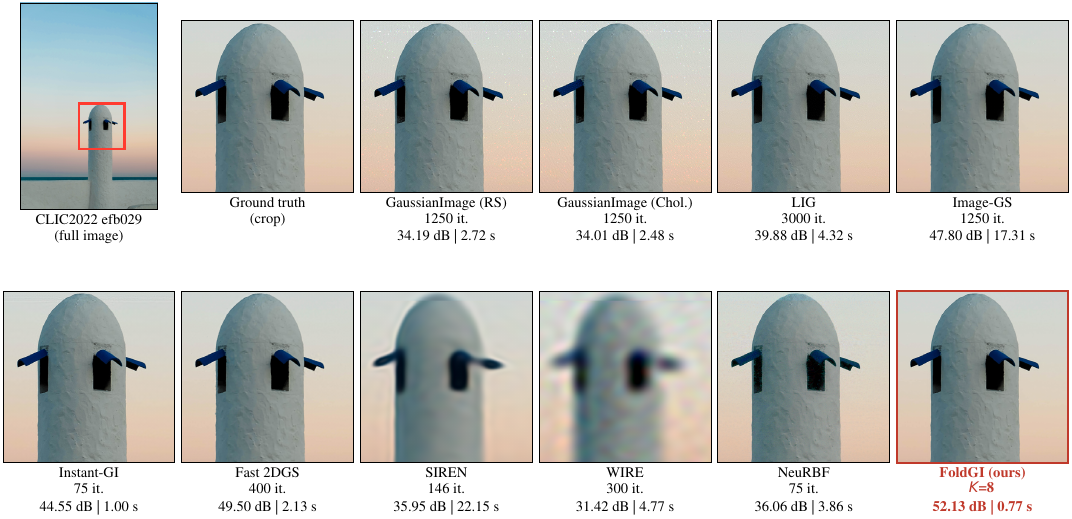}\label{fig:qual_clic}}\\[2pt]
\subfloat[Tecnick]{\includegraphics[width=0.9\textwidth]{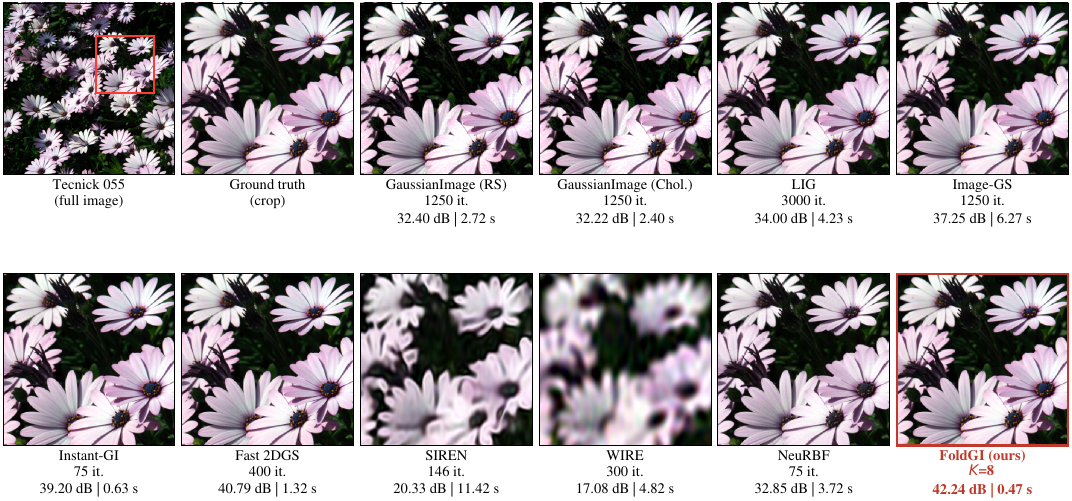}\label{fig:qual_tecnick}}
\caption{Qualitative comparison of final reconstruction quality on (a) CLIC2022 and (b) Tecnick at original resolution. Ours uses $K=8$ calls. Below each crop are the number of iterations, the PSNR of this image, and the time.}
\label{fig:qual_final_b}
\end{figure*}
\begin{figure*}[!t]
\centering
\includegraphics[width=0.9\textwidth]{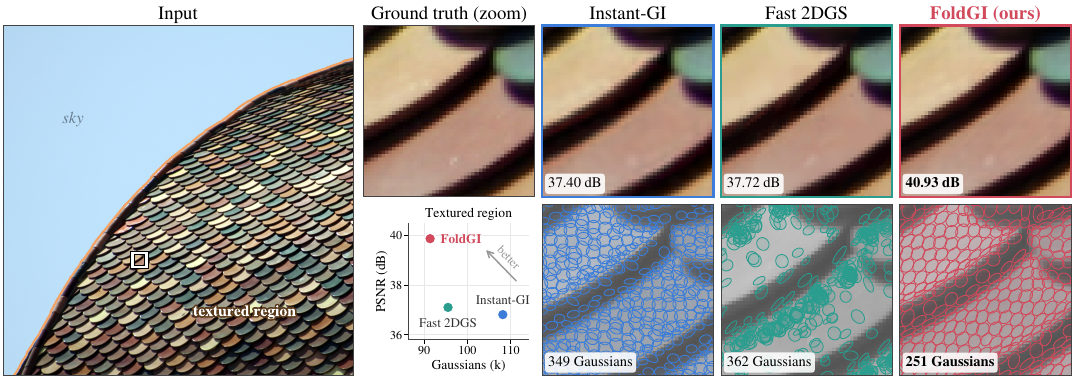}
\caption{Gaussian allocation in a textured region (Tecnick, $1200\times1200$). Left: input; the textured region (orange contour) contains all pixels outside the sky, and the box marks the zoomed crop. Top right: the crop of the ground truth and of the reconstructions, with the PSNR of the crop. Bottom right: number of Gaussians versus PSNR inside the textured region, and the $1\sigma$ ellipses and the number of the Gaussians in the crop. The compared methods use the iterations of Table~\ref{tab:final}; ours uses $K=8$ calls.}
\label{fig:texcmp}
\end{figure*}
\subsection{Qualitative Evaluation}\label{sec:qual}

\paragraph{Feedforward initialization}
Fig.~\ref{fig:qual_ff} compares our feedforward prediction with the reconstructions of the other methods. Both GaussianImage parameterizations still leave colored speckles on the bright background and the rock surface, Fast 2DGS flattens the rock texture into patches, and SIREN and WIRE recover only blurred contours. Our method preserves the texture and edges of the rock without these speckles after a single network pass (0.02~s).

\begin{table}[!t]
\caption{Quantitative comparison of feedforward initialization on the DIV2K validation set resized to $512\times512$. Iter.: iterations; \#G: number of Gaussians. Bold values indicate the best value in each column.}
\label{tab:ff}
\centering
\scriptsize
\setlength{\tabcolsep}{2pt}
\begin{tabular*}{\columnwidth}{@{\extracolsep{\fill}}lcccccc@{}}
\toprule
Method & Iter. & \#G & PSNR$\uparrow$ & MS-SSIM$\uparrow$ & LPIPS$\downarrow$ & Time (s)$\downarrow$ \\
\midrule
GaussianImage-RS & 1000 & 28.9k & 31.37 & 0.9715 & 0.164 & 2.111 \\
GaussianImage-Chol. & 1000 & 28.9k & 31.06 & 0.9706 & 0.160 & 1.928 \\
LIG & 2500 & 28.9k & 30.83 & 0.9769 & 0.190 & 3.610 \\
Image-GS & 600 & 28.9k & \textbf{31.62} & 0.9884 & 0.085 & 2.151 \\
Instant-GI & 0 & 29.2k & 30.94 & 0.9809 & 0.076 & 0.163 \\
Fast 2DGS & 50 & 28.9k & 31.06 & 0.9849 & 0.124 & 0.112 \\
SIREN & 200 & -- & 24.22 & 0.8911 & 0.482 & 5.531 \\
WIRE & 300 & -- & 22.00 & 0.7998 & 0.677 & 4.854 \\
NeuRBF & 50 & -- & 29.19 & 0.9676 & 0.144 & 1.073 \\
\midrule
\textbf{FoldGI (FF)} & -- & 28.9k & 31.40 & \textbf{0.9906} & \textbf{0.055} & \textbf{0.023} \\
\bottomrule
\end{tabular*}
\end{table}
\paragraph{Eight-call refinement}
Figs.~\ref{fig:qual_final_a} and~\ref{fig:qual_final_b} compare our results with $K=8$ against the other methods at original resolution. Fig.~\ref{fig:qual_final_a} shows the full reconstructions together with their error maps. On the DIV2K image, the errors of GaussianImage, LIG, and Image-GS spread over the masonry and the edges of the arches, and SIREN and WIRE blur the whole scene. On KODAK, the errors of the compared methods concentrate on the shutters and the foliage. On both images, our method has the lowest mean absolute error. On CLIC2022, GaussianImage leaves colored speckles in the smooth sky gradient, NeuRBF alters the colors inside the window openings, and WIRE produces colored blotches. On Tecnick, GaussianImage and NeuRBF produce grain on the petals, while our petal edges and flower centers are closest to the ground truth.

\paragraph{Gaussian allocation in textured regions}
Instant-GI and Fast 2DGS concentrate their Gaussians on complex texture, whereas our predictor places one Gaussian per $3\times3$-pixel cell everywhere. Fig.~\ref{fig:texcmp} examines whether this uniform allocation limits the quality where the texture is complex. On a Tecnick image of a tiled roof against the sky, we take all pixels outside the sky (57\% of the image) as the textured region. Inside this region, Instant-GI and Fast 2DGS use 108.2k and 95.5k Gaussians and reach 36.82~dB and 37.10~dB, whereas our method uses 91.4k Gaussians and reaches 39.87~dB. In the zoomed crop, our 251 Gaussians form a regular, overlapping layout of ellipses elongated along the edges of the roof tiles; Instant-GI covers the same area with 349 nearly isotropic Gaussians, and Fast 2DGS clusters its 362 Gaussians on a few edges and leaves the roof tile interiors sparsely covered.

\begin{table*}[t]
\caption{Quantitative comparison of final reconstruction quality on DIV2K, Kodak, CLIC2022, and Tecnick at original resolution. Iter.: iterations; time in seconds per image. The Gaussian-based methods use about the same number of Gaussians as ours (within 3.1\% on average over a dataset), except Instant-GI, which keeps its own allocation. Higher PSNR and MS-SSIM and lower LPIPS and time are better; bold values indicate the best value in each column.}
\label{tab:final}
\centering
\scriptsize
\setlength{\tabcolsep}{1.2pt}
\begin{tabular*}{\textwidth}{@{\extracolsep{\fill}}llc*{16}{c}@{}}
\toprule
 & & & \multicolumn{4}{c}{DIV2K} & \multicolumn{4}{c}{Kodak} & \multicolumn{4}{c}{CLIC2022} & \multicolumn{4}{c}{Tecnick} \\
\cmidrule(lr){4-7}\cmidrule(lr){8-11}\cmidrule(lr){12-15}\cmidrule(lr){16-19}
Method & Venue & Iter. & PSNR & MS-SSIM & LPIPS & Time & PSNR & MS-SSIM & LPIPS & Time & PSNR & MS-SSIM & LPIPS & Time & PSNR & MS-SSIM & LPIPS & Time \\
\midrule
GaussianImage-RS & ECCV'24 & 1250 & 32.91 & 0.9837 & 0.090 & 2.63 & \textbf{35.01} & 0.9891 & 0.056 & 2.60 & 32.02 & 0.9524 & 0.259 & 2.68 & 33.34 & 0.9719 & 0.167 & 2.64 \\
GaussianImage-Chol. & ECCV'24 & 1250 & 32.46 & 0.9827 & 0.093 & 2.41 & 34.50 & 0.9880 & 0.061 & 2.42 & 31.72 & 0.9508 & 0.257 & 2.51 & 33.12 & 0.9712 & 0.163 & 2.44 \\
LIG & AAAI'25 & 3000 & 31.66 & 0.9852 & 0.125 & 4.28 & 32.84 & 0.9832 & 0.118 & 4.29 & 33.51 & 0.9754 & 0.219 & 4.40 & 34.60 & 0.9823 & 0.164 & 4.31 \\
Image-GS & SIGGRAPH'25 & 1250 & 32.33 & 0.9910 & 0.060 & 3.90 & 33.33 & 0.9865 & 0.104 & 4.18 & 35.32 & 0.9883 & 0.126 & 12.63 & 36.13 & 0.9917 & 0.067 & 7.36 \\
Instant-GI & ICCV'25 & 75 & 33.75 & 0.9939 & 0.043 & 0.32 & 34.60 & 0.9920 & 0.075 & 0.33 & 36.83 & 0.9920 & 0.098 & 1.01 & 37.26 & 0.9923 & 0.080 & 0.65 \\
Fast 2DGS & WACVW'26 & 400 & \textbf{34.50} & 0.9938 & 0.049 & 0.75 & 34.92 & 0.9907 & 0.088 & 0.81 & 36.08 & 0.9882 & 0.141 & 2.18 & 37.06 & 0.9930 & 0.073 & 1.34 \\
SIREN & NeurIPS'20 & 146 & 24.02 & 0.8911 & 0.500 & 2.49 & 25.21 & 0.8712 & 0.568 & 3.12 & 24.31 & 0.7826 & 0.607 & 22.81 & 23.92 & 0.8156 & 0.531 & 11.44 \\
WIRE & CVPR'23 & 300 & 23.00 & 0.8557 & 0.603 & 3.81 & 24.18 & 0.8344 & 0.672 & 4.78 & 22.35 & 0.6933 & 0.704 & 4.83 & 21.71 & 0.7203 & 0.657 & 4.84 \\
NeuRBF & ICCV'23 & 75 & 33.36 & 0.9869 & 0.045 & 1.01 & 34.33 & 0.9856 & 0.050 & 1.08 & 33.39 & 0.9745 & 0.119 & 4.00 & 33.99 & 0.9791 & 0.073 & 3.57 \\
\midrule
\textbf{FoldGI ($K$=4)} & -- & -- & 33.42 & 0.9945 & 0.028 & \textbf{0.11} & 34.12 & 0.9933 & 0.040 & \textbf{0.13} & 37.38 & 0.9946 & 0.041 & \textbf{0.52} & 37.88 & 0.9959 & 0.029 & \textbf{0.30} \\
\textbf{FoldGI ($K$=8)} & -- & -- & 34.19 & \textbf{0.9954} & \textbf{0.022} & 0.18 & 35.00 & \textbf{0.9942} & \textbf{0.033} & 0.22 & \textbf{37.98} & \textbf{0.9952} & \textbf{0.034} & 0.84 & \textbf{38.61} & \textbf{0.9964} & \textbf{0.024} & 0.47 \\
\bottomrule
\end{tabular*}
\end{table*}
\begin{table}[!t]
\caption{Time for each method to reach the PSNR of our method after feedforward prediction (FF) and after $K=4$ and $K=8$ calls on DIV2K at original resolution, with every method run on a single GPU. Time in seconds per image; $\times$: multiple of our time for the same PSNR. ``$>$'' indicates that the PSNR is not reached within the measured budget, whose end is given instead.}
\label{tab:ttr}
\centering
\scriptsize
\setlength{\tabcolsep}{2pt}
\begin{tabular*}{\columnwidth}{@{\extracolsep{\fill}}l*{6}{c}@{}}
\toprule
 & \multicolumn{2}{c}{FF (30.01 dB)} & \multicolumn{2}{c}{$K$=4 (33.42 dB)} & \multicolumn{2}{c}{$K$=8 (34.19 dB)} \\
\cmidrule(lr){2-3}\cmidrule(lr){4-5}\cmidrule(lr){6-7}
Method & Time & $\times$ & Time & $\times$ & Time & $\times$ \\
\midrule
Instant-GI & 0.244 & 6.7$\times$ & 0.452 & 4.0$\times$ & 0.678 & 3.7$\times$ \\
Fast 2DGS & 0.120 & 3.3$\times$ & 0.641 & 5.7$\times$ & 0.935 & 5.2$\times$ \\
NeuRBF & 1.523 & 41.8$\times$ & 1.933 & 17.3$\times$ & 2.083 & 11.5$\times$ \\
GaussianImage-Chol. & 1.865 & 51.2$\times$ & 2.879 & 25.7$\times$ & 3.347 & 18.5$\times$ \\
GaussianImage-RS & 1.990 & 54.6$\times$ & 2.987 & 26.7$\times$ & 3.357 & 18.5$\times$ \\
LIG & 3.562 & 97.8$\times$ & $>$4.34 & $>$39$\times$ & $>$4.34 & $>$24$\times$ \\
Image-GS & 5.015 & 138$\times$ & $>$5.17 & $>$46$\times$ & $>$5.17 & $>$29$\times$ \\
SIREN & $>$4.85 & $>$133$\times$ & $>$4.85 & $>$43$\times$ & $>$4.85 & $>$27$\times$ \\
WIRE & $>$4.51 & $>$124$\times$ & $>$4.51 & $>$40$\times$ & $>$4.51 & $>$25$\times$ \\
\midrule
\textbf{FoldGI} & \textbf{0.036} & \textbf{1.0$\times$} & \textbf{0.112} & \textbf{1.0$\times$} & \textbf{0.181} & \textbf{1.0$\times$} \\
\bottomrule
\end{tabular*}
\end{table}
\subsection{Quantitative Evaluation}\label{sec:quant}

Per-image optimization methods can reach higher quality with sufficient iterations, but their encoding time grows accordingly. To compare under practical time constraints, we limit their iterations, and the numbers are listed in the Iter.\ column of each table. This comparison is not intended to diminish these methods, but to assess the reconstruction quality each method can reach within a limited encoding time.

\paragraph{Feedforward initialization}
Table~\ref{tab:ff} compares feedforward prediction on the DIV2K validation set resized to $512\times512$. Our predictor takes 0.023~s and reaches 31.40~dB, with the best MS-SSIM and LPIPS among all methods. Instant-GI, which also initializes by network prediction, takes 0.163~s and is lower on all three metrics. Fast 2DGS and GaussianImage take 0.112~s and 2.111~s and reach 31.06~dB and 31.37~dB, respectively. Image-GS yields 0.22~dB higher PSNR with worse MS-SSIM and LPIPS at 94 times our~runtime.

\paragraph{Eight-call refinement}
Table~\ref{tab:final} reports the final quality on the four datasets. With $K=8$, our method achieves the best MS-SSIM and LPIPS on all four datasets and the best PSNR on CLIC2022 and Tecnick, exceeding the best compared method by 1.15~dB and 1.35~dB, respectively. On Kodak, it is on par with the best compared method, GaussianImage-RS (35.00~dB versus 35.01~dB), and on DIV2K, Fast 2DGS is 0.31~dB higher in PSNR but takes 0.75~s, 4.2 times our 0.18~s. Our time with $K=8$ is 0.18--0.84~s, shorter than that of every compared method on all four datasets; Instant-GI, the fastest compared method, takes 0.32--1.01~s.

Even where the PSNR values are close, our MS-SSIM and LPIPS remain clearly better, with LPIPS 34\%--65\% lower than that of the best compared method. This relates to where each method starts its optimization. Most compared methods minimize the pixel-wise mean squared error, so within limited iterations their error reduction comes mainly from large smooth regions, while fine textures and edges need more iterations to fit; the speckles and patches in Figs.~\ref{fig:qual_final_a} and~\ref{fig:qual_final_b} arise from this. Our predictor is trained with an additional structural similarity constraint and covers the whole image with dense small-scale Gaussians. Textures and edges are therefore largely in place before refinement begins, and the learned optimizer only needs to reduce the remaining residual.

With $K=4$, our time drops further to 0.11--0.52~s, the shortest on all four datasets. On CLIC2022 and Tecnick, $K=4$ already exceeds every compared method. On DIV2K and Kodak, some compared methods exceed our $K=4$ PSNR, but our $K=4$ MS-SSIM and LPIPS remain the best.

\begin{table}[!t]
\caption{Learned optimization versus traditional optimizers under equal time (PSNR in dB). All methods start from the same feedforward prediction and use the same Gaussians and renderer. Adan and Adam use the setting of GaussianImage (learning rate $10^{-3}$, no warm-up) and run as many iterations (Iter.) as fit in the time of our $K$ calls, including the feedforward pass. Time in seconds per image.}
\label{tab:abl_optim}
\centering
\scriptsize
\setlength{\tabcolsep}{2pt}
\begin{tabular*}{\columnwidth}{@{\extracolsep{\fill}}ccc*{6}{c}@{}}
\toprule
 & & & \multicolumn{3}{c}{DIV2K} & \multicolumn{3}{c}{Kodak} \\
\cmidrule(lr){4-6}\cmidrule(lr){7-9}
$K$ & Time & Iter. & Ours & Adan & Adam & Ours & Adan & Adam \\
\midrule
1 & 0.043 & 4 & \textbf{32.99} & 31.69 & 31.68 & \textbf{32.23} & 31.06 & 31.05 \\
2 & 0.059 & 8 & \textbf{33.84} & 31.87 & 31.86 & \textbf{33.09} & 31.18 & 31.18 \\
4 & 0.090 & 16 & \textbf{34.76} & 32.09 & 32.09 & \textbf{34.14} & 31.35 & 31.34 \\
8 & 0.153 & 33 & \textbf{35.63} & 32.36 & 32.38 & \textbf{35.11} & 31.57 & 31.58 \\
16 & 0.278 & 66 & \textbf{36.38} & 32.70 & 32.73 & \textbf{35.92} & 31.87 & 31.88 \\
32 & 0.529 & 133 & \textbf{36.93} & 33.21 & 33.23 & \textbf{36.52} & 32.32 & 32.33 \\
\bottomrule
\end{tabular*}
\end{table}
\begin{figure}[!t]
\centering
\includegraphics[width=\columnwidth]{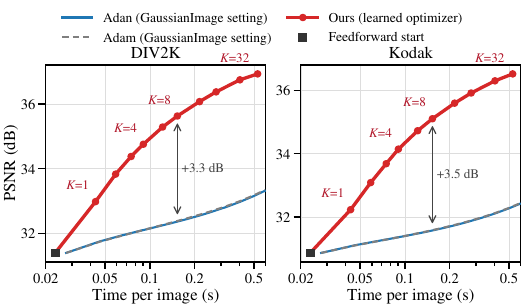}
\caption{PSNR versus time of our learned optimizer and of Adan and Adam. All start from the same feedforward prediction (square) and refine the same Gaussians with the same renderer; Adan and Adam use the setting of GaussianImage. Our points correspond to $K=1$, 2, 3, 4, 6, 8, 12, 16, 24, and 32 calls. The time per image includes the feedforward pass; the arrows mark the gap at the time of $K=8$.}
\label{fig:abl_optim}
\end{figure}
\paragraph{Time to equal quality}
Table~\ref{tab:ttr} compares the time each method needs to reach the same quality on DIV2K at original resolution, where the compared methods are strongest in Table~\ref{tab:final}. We follow the PSNR of each compared method during its optimization and report the time at which it first reaches the PSNR of our results after feedforward prediction and after $K=4$ and $K=8$ calls. Instant-GI and Fast 2DGS, which also start from network predictions, are the fastest compared methods, yet they need 3.7 and 5.2 times our time to reach the PSNR of our $K=8$ result, NeuRBF needs 11.5 times, and both GaussianImage parameterizations need 18.5 times. Thus, although Fast 2DGS ends with a higher PSNR in Table~\ref{tab:final}, it needs about five times our time to match our $K=8$ result. LIG, Image-GS, SIREN, and WIRE do not reach this PSNR within the measured budget. Our single feedforward pass takes 0.036~s, whereas the fastest compared method needs 0.120~s to reach the same PSNR.

\begin{table}[!t]
\caption{Effect of the training stages of the learned optimizer. Calls: number of learned calls at inference; time in seconds per image, including the feedforward pass. With four calls, the base optimizer runs the first half of its trained eight-call schedule; cycled twice, it is the teacher of the second distillation stage.}
\label{tab:abl_stage}
\centering
\scriptsize
\setlength{\tabcolsep}{2pt}
\begin{tabular*}{\columnwidth}{@{\extracolsep{\fill}}lcc*{4}{c}@{}}
\toprule
 & & & \multicolumn{2}{c}{DIV2K} & \multicolumn{2}{c}{Kodak} \\
\cmidrule(lr){4-5}\cmidrule(lr){6-7}
Model & Calls & Time & PSNR & LPIPS & PSNR & LPIPS \\
\midrule
Feedforward prediction & 0 & 0.023 & 31.40 & 0.055 & 30.86 & 0.076 \\
\midrule
Base optimizer & 8 & 0.153 & 35.04 & 0.018 & 34.13 & 0.029 \\
 & 4 & 0.090 & 33.80 & 0.027 & 32.96 & 0.041 \\
Base optimizer, schedule cycled twice & 16 & 0.278 & 35.93 & 0.013 & 35.33 & 0.020 \\
Distillation, 2 steps per call & 4 & 0.090 & 34.43 & 0.022 & 33.61 & 0.036 \\
Distillation, 4 steps per call & 4 & 0.090 & 34.65 & 0.021 & 34.03 & 0.035 \\
\midrule
\textbf{+ Random-length fine-tuning} & 4 & 0.090 & 34.76 & 0.021 & 34.14 & 0.034 \\
 & 8 & 0.153 & 35.63 & 0.016 & 35.11 & 0.027 \\
 & 16 & 0.278 & 36.38 & 0.012 & 35.92 & 0.021 \\
\bottomrule
\end{tabular*}
\end{table}
\subsection{Ablation Study}\label{sec:ablation}
The ablations are conducted on the DIV2K validation set and Kodak, and each image is processed as a single tile on one GPU. All times are measured on an otherwise idle GPU and include the feedforward pass.

\paragraph{\texorpdfstring{Learned optimization versus traditional optimizers}{Learned optimization versus traditional optimizers}}
In Table~\ref{tab:abl_optim}, we replace the learned optimizer with Adan~\cite{xie2024adan} and Adam~\cite{kingma2015adam} under the setting of GaussianImage~\cite{gaussianimage2024}. All three start from the same feedforward prediction and refine the same Gaussians with the same renderer, and the traditional optimizers run as many iterations as fit in the time of our $K$ calls. One learned call takes about 16~ms, roughly four times an Adan iteration, but it makes a much larger correction. Under the same time, our method leads at every $K$, and the gap widens with time, from 1.3~dB at $K=1$ to more than 3.2~dB for $K\ge8$ on DIV2K. Adan and Adam perform almost identically, indicating that the gain comes from the learned updates rather than from the choice of traditional optimizer. Fig.~\ref{fig:abl_optim} plots the same comparison against time: within the 0.53~s that our method needs for 32 calls, Adan and Adam only slightly exceed the PSNR of our single call at 0.043~s.

\paragraph{Training stages}
Table~\ref{tab:abl_stage} evaluates the optimizer after each training stage. With eight calls, the base optimizer improves the feedforward prediction on DIV2K by about 3.6~dB. With four calls, at the same time as four distilled calls, it reaches only 33.80~dB, since its step bound of $1/8$ per call was trained for eight calls. The two distillation stages make four calls cover the full refinement and exceed this four-call result by 0.85~dB on DIV2K and 1.07~dB on Kodak; after random-length fine-tuning, four calls fall only 0.28~dB short of the eight-call base optimizer at 59\% of its time. Given the same number of calls, the final optimizer even surpasses both of its teachers, by 0.59~dB over the base optimizer at $K=8$ and by 0.45~dB over the 16-step teacher at $K=16$. Each stage therefore contributes, and the student outperforms its teachers at equal time.

\begin{figure}[!t]
\centering
\includegraphics[width=\columnwidth]{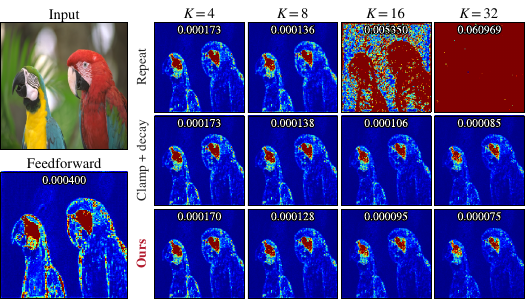}
\caption{Error maps for calls beyond the four training calls (Kodak image). Left: input and error of the feedforward prediction. Right: error after $K$ calls when the four-call schedule is repeated (Repeat), with the clamped phase and the square-root decay of the step bound but without fine-tuning (Clamp + decay), and with the same schedule after random-length fine-tuning (Ours). Squared error averaged over RGB and over $4\times4$-pixel blocks, on one linear color scale from 0 (blue) to $10^{-3}$ (red); the numbers are the mean squared errors of the maps.}
\label{fig:abl_heat}
\end{figure}

\begin{table}[!t]
\caption{Call-count extrapolation beyond the four training calls (PSNR in dB). Repeat: the training schedule restarts after four calls; Clamp: the phase keeps its last trained value.}
\label{tab:abl_extra}
\centering
\scriptsize
\setlength{\tabcolsep}{1.5pt}
\begin{tabular*}{\columnwidth}{@{\extracolsep{\fill}}l*{8}{c}@{}}
\toprule
 & \multicolumn{4}{c}{DIV2K} & \multicolumn{4}{c}{Kodak} \\
\cmidrule(lr){2-5}\cmidrule(lr){6-9}
Number of calls $K$ & 4 & 8 & 16 & 32 & 4 & 8 & 16 & 32 \\
\midrule
\multicolumn{9}{@{}l}{\textit{(a) No fine-tuning; step bound $b_k$ of the calls $k\ge4$}} \\
Repeat & 34.64 & 34.20 & 18.72 & 10.81 & 34.02 & 33.92 & 18.34 & 11.20 \\
Clamp, $b_k=1/2$ & 34.65 & 35.12 & 27.82 & 13.54 & 34.03 & 34.80 & 26.54 & 13.57 \\
Clamp, $b_k=1/4$ & 34.65 & \textbf{35.46} & 35.76 & 27.26 & 34.03 & \textbf{34.97} & \textbf{35.45} & 24.90 \\
Clamp, $b_k=1/(2(k-2))$ & 34.64 & 35.25 & 35.62 & 35.91 & 34.03 & 34.73 & 35.18 & 35.52 \\
Clamp, $b_k=1/(4\sqrt{k-3})$ & 34.65 & 35.30 & \textbf{35.84} & \textbf{36.31} & 34.03 & 34.78 & 35.41 & \textbf{35.99} \\
\midrule
\multicolumn{9}{@{}l}{\textit{(b) Fine-tuning with clamp, $b_k=1/(4\sqrt{k-3})$}} \\
$K=4$, 3k updates & \textbf{34.79} & 35.45 & 36.00 & 36.51 & \textbf{34.19} & 34.94 & 35.59 & 36.14 \\
Random $K$, 3k updates (ours) & 34.76 & \textbf{35.63} & \textbf{36.38} & \textbf{36.93} & 34.14 & \textbf{35.11} & \textbf{35.92} & \textbf{36.52} \\
\bottomrule
\end{tabular*}
\end{table}
\paragraph{Call-count extrapolation}
Table~\ref{tab:abl_extra} examines calls beyond the trained range. Repeating the training schedule after the fourth call re-enables the initial phase and the large early step bound, and the PSNR collapses already at $K=16$. Clamping the phase alone also collapses with more calls, whether the last step bound is kept or replaced by a smaller constant; only step bounds that decay with the call index improve the PSNR monotonically. Among them, the square-root decay performs best at $K=32$, and without any additional training, the 28 extra calls yield a gain of 1.66~dB. Random-length fine-tuning further enlarges this gain: with the same 3000 updates, it matches fine-tuning with $K=4$ at four calls and leads by about 0.2--0.4~dB with more calls. As a result, a single set of weights improves by 2.17~dB from 4 to 32 calls. Fig.~\ref{fig:abl_heat} shows the corresponding error maps on a Kodak image. When the schedule is repeated, the error at $K=16$ saturates on the parrots and spreads into the background, and at $K=32$ it covers the whole image. With the clamped phase and the square-root decay, the error keeps decreasing as $K$ grows, and our fine-tuned optimizer has the lowest error at every $K$; the remaining error concentrates on the fine stripes of the faces.

\paragraph{Training of the learned optimizer}
Tables~\ref{tab:abl_fm} and~\ref{tab:abl_input} examine how the base optimizer is trained and which feedback it receives. Since every variant has to be trained from scratch, all rows share a reduced budget of 2k updates and are evaluated after eight calls, so their PSNR is lower than that of the fully trained base optimizer in Table~\ref{tab:abl_stage}. In Table~\ref{tab:abl_fm}, regressing the velocity along the straight path from the feedforward prediction to a per-image Adam solution, as in standard flow matching, yields an optimizer that degrades its input: the PSNR on DIV2K drops from 31.40~dB to 27.50~dB after eight calls. The regression error in the parameter space does not reflect the reconstruction error, and the states reached at inference leave the straight path on which the network is trained. %
\begin{table}[!t]
\caption{Training of the learned optimizer. Base optimizer ($K=8$) trained from scratch with the same reduced budget (2k updates) for every row; results after 8 calls. Path: states on the straight path from the feedforward prediction to a per-image Adam solution; unrolled: states produced by the optimizer itself.}
\label{tab:abl_fm}
\centering
\scriptsize
\setlength{\tabcolsep}{2pt}
\begin{tabular*}{\columnwidth}{@{\extracolsep{\fill}}l*{4}{c}@{}}
\toprule
 & \multicolumn{2}{c}{DIV2K} & \multicolumn{2}{c}{Kodak} \\
\cmidrule(lr){2-3}\cmidrule(lr){4-5}
Variant & PSNR & LPIPS & PSNR & LPIPS \\
\midrule
Feedforward prediction & 31.40 & 0.055 & 30.86 & 0.076 \\
\midrule
Path, velocity regression (flow matching) & 27.50 & 0.081 & 28.01 & 0.117 \\
Path, reconstruction loss & 33.31 & 0.031 & 32.67 & 0.047 \\
Unrolled (ours) & \textbf{33.94} & \textbf{0.027} & \textbf{33.04} & \textbf{0.043} \\
\bottomrule
\end{tabular*}
\end{table}
\begin{table}[t]
\caption{Feedback inputs of the learned optimizer. Base optimizer ($K=8$) trained from scratch with the same reduced budget (2k updates) for every row; results after 8 calls. A removed input is taken out of the network before training.}
\label{tab:abl_input}
\centering
\scriptsize
\setlength{\tabcolsep}{2pt}
\begin{tabular*}{\columnwidth}{@{\extracolsep{\fill}}l*{4}{c}@{}}
\toprule
 & \multicolumn{2}{c}{DIV2K} & \multicolumn{2}{c}{Kodak} \\
\cmidrule(lr){2-3}\cmidrule(lr){4-5}
Variant & PSNR & LPIPS & PSNR & LPIPS \\
\midrule
Feedforward prediction & 31.40 & 0.055 & 30.86 & 0.076 \\
\midrule
w/o gradient features $\hat g$ & 31.66 & 0.059 & 31.13 & 0.081 \\
w/o residual condition & 33.65 & 0.031 & 32.73 & 0.048 \\
Full input (ours) & \textbf{33.87} & \textbf{0.028} & \textbf{32.97} & \textbf{0.044} \\
\bottomrule
\end{tabular*}
\end{table}
\begin{figure}[!t]
\centering
\includegraphics[width=\columnwidth]{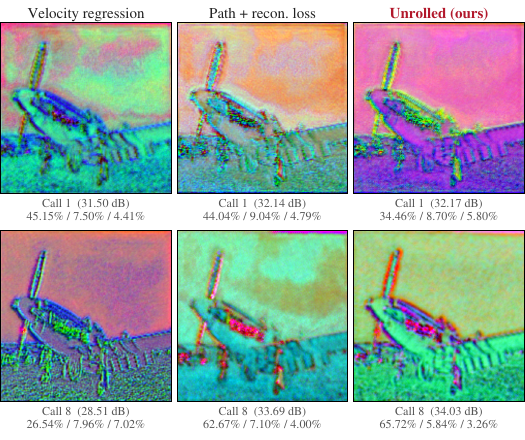}
\caption{Features of the update network for the three training schemes of Table~\ref{tab:abl_fm} (Kodak image). Each map is the last decoder feature map (64 channels) after the first and the eighth call, reduced to its first three principal components and shown as RGB. Below each map: PSNR after the call and the shares of the variance explained by the three components.}
\label{fig:abl_feat}
\end{figure}
Supervising the same path states with the reconstruction error after each call removes the first problem and reaches 33.31~dB. Unrolling the calls on the optimizer's own states also removes the second and raises the PSNR by a further 0.63~dB on DIV2K and 0.37~dB on Kodak, to 33.94~dB and 33.04~dB, with the lowest LPIPS. The learned optimizer is therefore best supervised by the reconstruction quality on the states it actually visits, rather than by a prescribed path or velocity. Fig.~\ref{fig:abl_feat} visualizes the last decoder features of the update network by their first three principal components. With velocity regression, the features degenerate into high-frequency patterns as the calls proceed, and over the 24 Kodak images the share of the first component falls in every image, from 23.1\% to 13.7\% on average. With the reconstruction loss, the features become spatially coherent over the calls, and the share of the first component rises in every image; our eighth-call features are smooth within the sky and the grass and vary mainly along the contours of the aircraft.

\paragraph{Feedback inputs}
In Table~\ref{tab:abl_input}, a removed input is taken out of the network, and the network is trained again. Without the gradient features $\hat g$, eight calls improve the feedforward prediction by only 0.26~dB on DIV2K and 0.27~dB on Kodak, compared with 2.47~dB and 2.11~dB for the full input, and LPIPS even increases. The image and the residual show where the reconstruction is wrong but not how each Gaussian should change, whereas the Gaussian parameter gradients relate the residual to the position, shape, and color of every Gaussian. Removing the residual condition, in contrast, lowers the PSNR by only 0.22~dB and 0.24~dB, because the gradient features are computed from the residual and already carry its spatial distribution. The Gaussian parameter gradients are therefore the essential feedback of the learned optimizer.

\section{Conclusion}\label{sec:conclusion}
In this paper, we have proposed FoldGI, a fast framework for constructing 2D Gaussian image representations that combines feedforward prediction with learned optimization. A fully convolutional predictor produces a dense initial representation in a single forward pass, and a learned optimizer then refines it with rendering feedback, jointly correcting the geometry and color of all Gaussians within a few calls. To make each call effective, the optimizer is trained on its own rollouts under reconstruction supervision, and multi-step state transitions are distilled into single calls. To exploit larger time budgets, call-count extrapolation enables a single model to keep improving as the number of calls increases. Extensive experiments on four benchmark datasets demonstrate that FoldGI constructs high-quality representations in sub-second time and outperforms per-image optimizers such as Adan by a large margin under the same time budget.

\makeatletter
\renewcommand{\@IEEEBIOskipN}{2\baselineskip}
\renewcommand{\@textbottom}{\vskip\z@ plus 1fill}
\makeatother

\begin{IEEEbiography}[{\includegraphics[width=1in,height=1.25in,keepaspectratio]{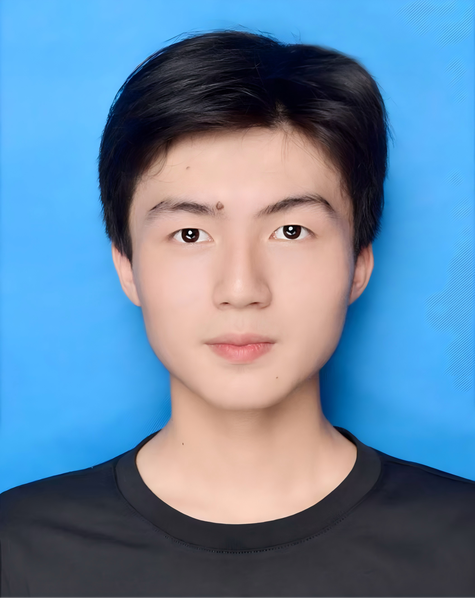}}]{Yicui Shi}
received the B.E. degree in automotive engineering from Chongqing University, Chongqing, China, in 2025, where he is currently pursuing a master's degree. His research interests include computer vision and Gaussian splatting.
\end{IEEEbiography}

\begin{IEEEbiography}[{\includegraphics[width=1in,height=1.25in,keepaspectratio]{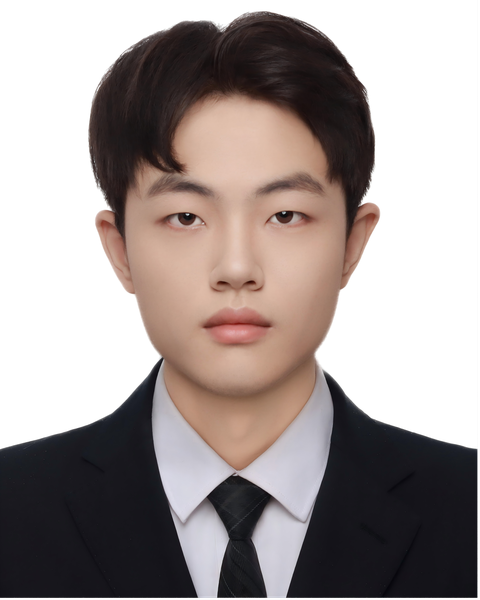}}]{Wenxuan Yu}
received the B.E. degree in mechanical design, manufacturing, and automation from Chongqing University, Chongqing, China, in 2025. He is currently pursuing the M.E. degree in mechanical engineering at Chongqing University. His research interests include computer vision, Gaussian splatting, and deep learning.
\end{IEEEbiography}

\begin{IEEEbiography}[{\includegraphics[width=0.9375in,height=1.25in]{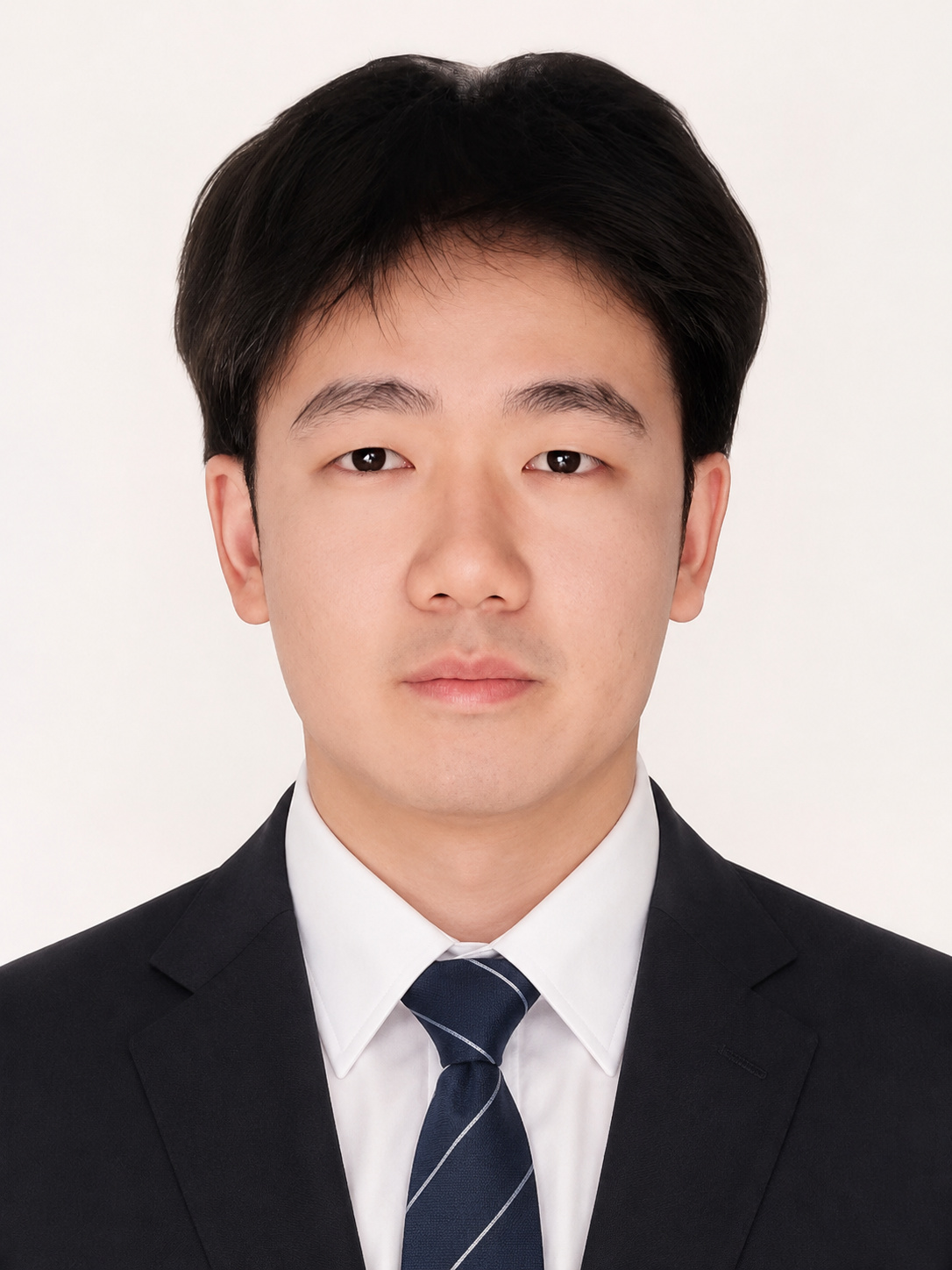}}]{Yuhan Chen}
received the master's degree from the College of Mechanical Engineering, Chongqing University of Technology, Chongqing, China, in 2024. He is currently pursuing the Ph.D. degree with the College of Mechanical and Vehicle Engineering, Chongqing University, Chongqing. His research interests include deep learning, low-level vision, and Gaussian splatting.
\end{IEEEbiography}

\begin{IEEEbiography}[{\includegraphics[width=1in,height=1.25in,keepaspectratio]{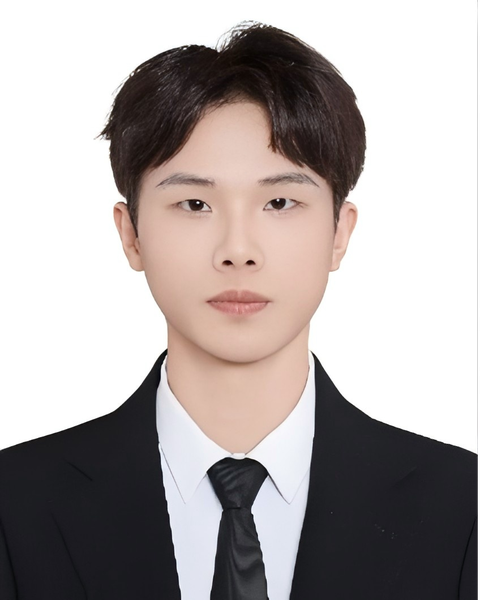}}]{Ying Fang}
received the B.E. degree in vehicle engineering from Chongqing University of Technology, Chongqing, China. He is currently pursuing the M.E. degree in mechanical engineering at Chongqing University, Chongqing. His research interests include computer vision, Gaussian splatting, and deep learning.
\end{IEEEbiography}

\begin{IEEEbiography}[{\includegraphics[width=1in,height=1.25in,keepaspectratio]{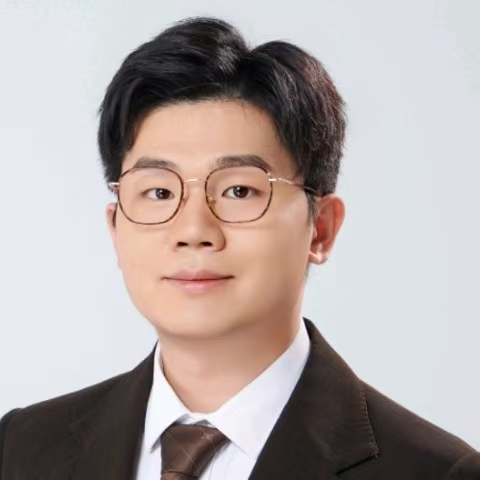}}]{Zhanhua Zhang}
received the Ph.D. degree in statistics from Xi'an Jiaotong University. He is currently a researcher at the Geely Automobile Research Institute and holds a postdoctoral position at the State Key Laboratory of CAD\&CG, Zhejiang University. His research interests include 3D computer vision, spatial intelligence, closed-loop simulation, and street-view data synthesis, with a focus on realistic virtual environments and generative models for autonomous driving and intelligent transportation systems.
\end{IEEEbiography}

\begin{IEEEbiography}[{\includegraphics[width=1in,height=1.25in,keepaspectratio]{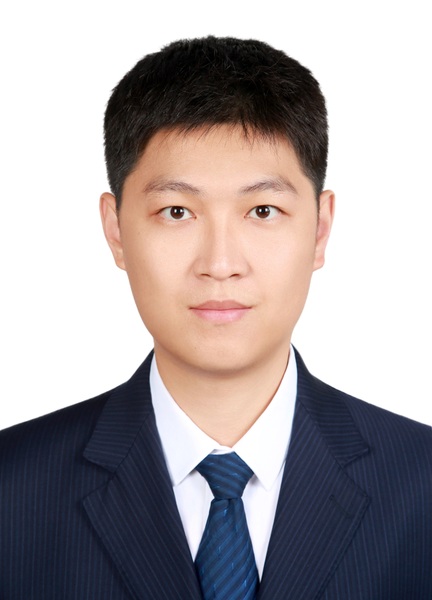}}]{Hao Sun}
received the B.E. degree in 2010 and the Ph.D. degree in 2017 from Jilin University, China. From 2018 to 2021, he served as an Assistant Researcher at Tsinghua University. He is currently a Senior Principal Engineer at Guangzhou Automobile Group Co., Ltd. His research interests include embodied vehicles, VLA models, and generative 3D world models.
\end{IEEEbiography}

\begin{IEEEbiography}[{\includegraphics[width=1in,height=1.25in,keepaspectratio]{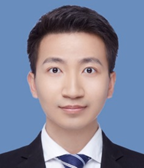}}]{Jie Li}
received the Ph.D. degree in mechanical engineering from Tsinghua University, Beijing, China, in 2024. He is currently an Associate Professor with the College of Mechanical and Vehicle Engineering, Chongqing University, Chongqing, China. His research interests include model predictive control, adaptive dynamic programming, and reinforcement learning.
\end{IEEEbiography}

\begin{IEEEbiography}[{\includegraphics[width=1in,height=1.25in,keepaspectratio]{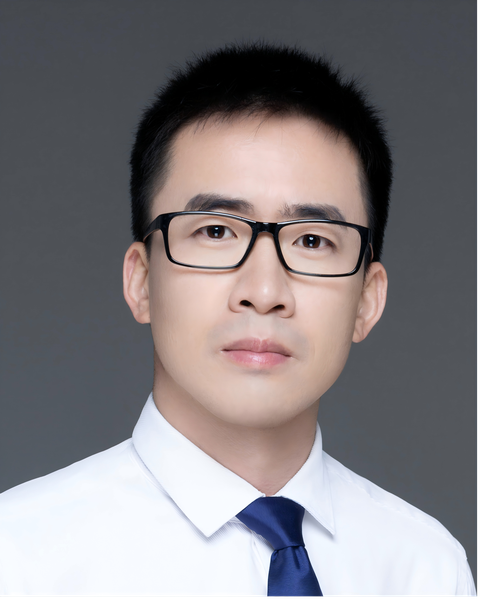}}]{Guofa Li}
(Senior Member, IEEE) received the Ph.D. degree in mechanical engineering from Tsinghua University, Beijing, China, in 2016. He is currently a Professor with Chongqing University, Chongqing, China, and is also affiliated with Chongqing Metropolitan College of Science and Technology, Chongqing. His research interests include environment perception, driver behavior analysis, and AI-based decision-making for autonomous vehicles and intelligent transportation systems. He serves as an Associate Editor for \emph{IEEE Transactions on Intelligent Transportation Systems}, \emph{IEEE Transactions on Affective Computing}, and \emph{IEEE Sensors Journal}.
\end{IEEEbiography}

\vfill

\begin{thebibliography}{10}
\providecommand{\url}[1]{#1}
\csname url@samestyle\endcsname
\providecommand{\newblock}{\relax}
\providecommand{\bibinfo}[2]{#2}
\providecommand{\BIBentrySTDinterwordspacing}{\spaceskip=0pt\relax}
\providecommand{\BIBentryALTinterwordstretchfactor}{4}
\providecommand{\BIBentryALTinterwordspacing}{\spaceskip=\fontdimen2\font plus
\BIBentryALTinterwordstretchfactor\fontdimen3\font minus
  \fontdimen4\font\relax}
\providecommand{\BIBforeignlanguage}[2]{{%
\expandafter\ifx\csname l@#1\endcsname\relax
\typeout{** WARNING: IEEEtran.bst: No hyphenation pattern has been}%
\typeout{** loaded for the language `#1'. Using the pattern for}%
\typeout{** the default language instead.}%
\else
\language=\csname l@#1\endcsname
\fi
#2}}
\providecommand{\BIBdecl}{\relax}
\BIBdecl

\bibitem{gaussianimage2024}
X.~Zhang \emph{et~al.}, ``{GaussianImage}: 1000 {FPS} image representation and
  compression by {2D} {Gaussian} splatting,'' in \emph{Proc. Eur. Conf. Comput.
  Vis. (ECCV)}, 2024, pp. 327--345, doi: \url{10.1007/978-3-031-72673-6_18}.

\bibitem{lig2025}
L.~Zhu \emph{et~al.}, ``Large images are {Gaussians}: High-quality large image
  representation with levels of {2D} {Gaussian} splatting,'' in \emph{Proc.
  AAAI Conf. Artif. Intell. (AAAI)}, vol.~39, no.~10, 2025, pp.
  10\,977--10\,985, doi: \url{10.1609/aaai.v39i10.33193}.

\bibitem{imagegs2025}
Y.~Zhang \emph{et~al.}, ``{Image-GS}: Content-adaptive image representation via
  {2D} {Gaussians},'' in \emph{Proc. ACM SIGGRAPH Conf. Papers}, 2025, pp.
  1--11, doi: \url{10.1145/3721238.3730596}.

\bibitem{instantgi2025}
Z.~Zeng, Y.~Wang, T.~Guan, C.~Yang, and L.~Ju, ``Instant {GaussianImage}: A
  generalizable and self-adaptive image representation via {2D} {Gaussian}
  splatting,'' in \emph{Proc. IEEE/CVF Int. Conf. Comput. Vis. (ICCV)}, 2025,
  pp. 27\,896--27\,905, doi: \url{10.1109/ICCV51701.2025.02589}.

\bibitem{fast2dgs2026}
H.~Wang \emph{et~al.}, ``Fast {2DGS}: Efficient image representation with deep
  {Gaussian} prior,'' in \emph{Proc. IEEE/CVF Winter Conf. Appl. Comput. Vis.
  Workshops (WACVW)}, 2026, pp. 1184--1193, doi:
  \url{10.1109/WACVW68408.2026.00129}.

\bibitem{air2026}
Z.~Zeng, Y.~Wang, Y.~Luo, and T.~Guan, ``{AIR}: Amortized image reconstruction
  framework for self-supervised feed-forward {2D} {Gaussian} splatting,'' 2026,
  arXiv:2605.20820.

\bibitem{kingma2015adam}
D.~P. Kingma and J.~Ba, ``Adam: A method for stochastic optimization,'' in
  \emph{Proc. Int. Conf. Learn. Represent. (ICLR)}, 2015.

\bibitem{xie2024adan}
X.~Xie, P.~Zhou, H.~Li, Z.~Lin, and S.~Yan, ``Adan: Adaptive {Nesterov}
  momentum algorithm for faster optimizing deep models,'' \emph{IEEE Trans.
  Pattern Anal. Mach. Intell.}, vol.~46, no.~12, pp. 9508--9520, Dec. 2024,
  doi: \url{10.1109/TPAMI.2024.3423382}.

\bibitem{l2o2016}
M.~Andrychowicz \emph{et~al.}, ``Learning to learn by gradient descent by
  gradient descent,'' in \emph{Proc. Adv. Neural Inf. Process. Syst.
  (NeurIPS)}, vol.~29, 2016, pp. 3981--3989.

\bibitem{adler2017}
J.~Adler and O.~{\"O}ktem, ``Solving ill-posed inverse problems using iterative
  deep neural networks,'' \emph{Inverse Probl.}, vol.~33, no.~12, Dec. 2017,
  {Art}. no. 124007, doi: \url{10.1088/1361-6420/aa9581}.

\bibitem{deepview2019}
J.~Flynn \emph{et~al.}, ``{DeepView}: View synthesis with learned gradient
  descent,'' in \emph{Proc. IEEE/CVF Conf. Comput. Vis. Pattern Recognit.
  (CVPR)}, 2019, pp. 2362--2371, doi: \url{10.1109/CVPR.2019.00247}.

\bibitem{chen2024g3r}
Y.~Chen, J.~Wang, Z.~Yang, S.~Manivasagam, and R.~Urtasun, ``{G3R}: Gradient
  guided generalizable reconstruction,'' in \emph{Proc. Eur. Conf. Comput. Vis.
  (ECCV)}, 2024, pp. 305--323, doi: \url{10.1007/978-3-031-72658-3_18}.

\bibitem{resplat2026}
H.~Xu, D.~Barath, A.~Geiger, and M.~Pollefeys, ``{ReSplat}: Learning recurrent
  {Gaussian} splatting,'' in \emph{Proc. Eur. Conf. Comput. Vis. (ECCV)}, 2026,
  pp. 364--382, doi: \url{10.1007/978-3-032-37435-6_20}.

\bibitem{chen2023pi}
S.~Chen, S.~Wong, L.~Chen, and Y.~Tian, ``Extending context window of large
  language models via positional interpolation,'' 2023, arXiv:2306.15595.

\bibitem{peng2024yarn}
B.~Peng, J.~Quesnelle, H.~Fan, and E.~Shippole, ``{YaRN}: Efficient context
  window extension of large language models,'' in \emph{Proc. Int. Conf. Learn.
  Represent. (ICLR)}, 2024.

\bibitem{siren2020}
V.~Sitzmann, J.~N.~P. Martel, A.~Bergman, D.~B. Lindell, and G.~Wetzstein,
  ``Implicit neural representations with periodic activation functions,'' in
  \emph{Proc. Adv. Neural Inf. Process. Syst. (NeurIPS)}, vol.~33, 2020, pp.
  7462--7473.

\bibitem{fourier2020}
M.~Tancik \emph{et~al.}, ``{Fourier} features let networks learn high frequency
  functions in low dimensional domains,'' in \emph{Proc. Adv. Neural Inf.
  Process. Syst. (NeurIPS)}, vol.~33, 2020, pp. 7537--7547.

\bibitem{wire2023}
V.~Saragadam, D.~LeJeune, J.~Tan, G.~Balakrishnan, A.~Veeraraghavan, and R.~G.
  Baraniuk, ``{WIRE}: Wavelet implicit neural representations,'' in \emph{Proc.
  IEEE/CVF Conf. Comput. Vis. Pattern Recognit. (CVPR)}, 2023, pp.
  18\,507--18\,516, doi: \url{10.1109/CVPR52729.2023.01775}.

\bibitem{instantngp2022}
T.~M{\"u}ller, A.~Evans, C.~Schied, and A.~Keller, ``Instant neural graphics
  primitives with a multiresolution hash encoding,'' \emph{ACM Trans. Graph.},
  vol.~41, no.~4, pp. 102:1--102:15, Jul. 2022, doi:
  \url{10.1145/3528223.3530127}.

\bibitem{neurbf2023}
Z.~Chen \emph{et~al.}, ``{NeuRBF}: A neural fields representation with adaptive
  radial basis functions,'' in \emph{Proc. IEEE/CVF Int. Conf. Comput. Vis.
  (ICCV)}, 2023, pp. 4159--4171, doi: \url{10.1109/ICCV51070.2023.00386}.

\bibitem{chen2024pixelharmonization}
J.~Chen, Y.~Zhang, Z.~Zou, K.~Chen, and Z.~Shi, ``Dense pixel-to-pixel
  harmonization via continuous image representation,'' \emph{IEEE Trans.
  Circuits Syst. Video Technol.}, vol.~34, no.~5, pp. 3876--3890, May 2024,
  doi: \url{10.1109/TCSVT.2023.3324591}.

\bibitem{learnedinit2021}
M.~Tancik \emph{et~al.}, ``Learned initializations for optimizing
  coordinate-based neural representations,'' in \emph{Proc. IEEE/CVF Conf.
  Comput. Vis. Pattern Recognit. (CVPR)}, 2021, pp. 2845--2854, doi:
  \url{10.1109/CVPR46437.2021.00287}.

\bibitem{liif2021}
Y.~Chen, S.~Liu, and X.~Wang, ``Learning continuous image representation with
  local implicit image function,'' in \emph{Proc. IEEE/CVF Conf. Comput. Vis.
  Pattern Recognit. (CVPR)}, 2021, pp. 8624--8634, doi:
  \url{10.1109/CVPR46437.2021.00852}.

\bibitem{kerbl2023gaussian}
B.~Kerbl, G.~Kopanas, T.~Leimk{\"u}hler, and G.~Drettakis, ``{3D} {Gaussian}
  splatting for real-time radiance field rendering,'' \emph{ACM Trans. Graph.},
  vol.~42, no.~4, pp. 139:1--139:14, Aug. 2023, doi: \url{10.1145/3592433}.

\bibitem{bao2025gaussiansurvey}
Y.~Bao \emph{et~al.}, ``{3D} {Gaussian} splatting: Survey, technologies,
  challenges, and opportunities,'' \emph{IEEE Trans. Circuits Syst. Video
  Technol.}, vol.~35, no.~7, pp. 6832--6852, Jul. 2025, doi:
  \url{10.1109/TCSVT.2025.3538684}.

\bibitem{gaussianimagepp2026}
T.~Li \emph{et~al.}, ``{GaussianImage++}: Boosted image representation and
  compression with {2D} {Gaussian} splatting,'' in \emph{Proc. AAAI Conf.
  Artif. Intell. (AAAI)}, vol.~40, no.~8, 2026, pp. 6442--6449, doi:
  \url{10.1609/aaai.v40i8.37572}.

\bibitem{sgi2026}
Z.~Pan \emph{et~al.}, ``{SGI}: Structured {2D} {Gaussians} for efficient and
  compact large image representation,'' in \emph{Proc. IEEE/CVF Conf. Comput.
  Vis. Pattern Recognit. (CVPR)}, 2026.

\bibitem{zhang2026bridging}
Y.~Zhang \emph{et~al.}, ``Bridging the gap between implicit and explicit
  representation for efficient image compression,'' \emph{IEEE Trans.
  Circuits Syst. Video Technol.}, vol.~36, no.~8, pp. 11081--11095, Aug. 2026,
  doi: \url{10.1109/TCSVT.2026.3687408}.

\bibitem{chen2026dehazegaussianimage}
Y.~Chen \emph{et~al.}, ``{Dehaze-GaussianImage}: Zero-shot dehazing via
  explicit {2D} {Gaussian} splatting representation,'' \emph{Opt. Laser
  Technol.}, vol.~204, Dec. 2026, {Art}. no. 116787, doi:
  \url{10.1016/j.optlastec.2026.116787}.

\bibitem{chen2026llgaussianimage}
Y.~Chen \emph{et~al.}, ``{LL-GaussianImage}: Efficient image representation
  for zero-shot low-light enhancement with {2D} {Gaussian} splatting,''
  2026, arXiv:2601.15772.

\bibitem{chen2026glfs}
Y.~Chen \emph{et~al.}, ``{Gaussian} light field splatting: A physical
  prior-driven vision transformer for low-light image enhancement,''
  \emph{IEEE Trans. Circuits Syst. Video Technol.}, early access, 2026,
  doi: \url{10.1109/TCSVT.2026.3753751}.

\bibitem{gregor2010lista}
K.~Gregor and Y.~LeCun, ``Learning fast approximations of sparse coding,'' in
  \emph{Proc. 27th Int. Conf. Mach. Learn. (ICML)}, 2010, pp. 399--406.

\bibitem{bengio2015scheduled}
S.~Bengio, O.~Vinyals, N.~Jaitly, and N.~Shazeer, ``Scheduled sampling for
  sequence prediction with recurrent neural networks,'' in \emph{Proc. Adv.
  Neural Inf. Process. Syst. (NeurIPS)}, vol.~28, 2015, pp. 1171--1179.

\bibitem{ross2011dagger}
S.~Ross, G.~J. Gordon, and J.~A. Bagnell, ``A reduction of imitation learning
  and structured prediction to no-regret online learning,'' in \emph{Proc. 14th
  Int. Conf. Artif. Intell. Statist. (AISTATS)}, vol.~15, 2011, pp. 627--635.

\bibitem{ning2023exposure}
M.~Ning, E.~Sangineto, A.~Porrello, S.~Calderara, and R.~Cucchiara, ``Input
  perturbation reduces exposure bias in diffusion models,'' in \emph{Proc. 40th
  Int. Conf. Mach. Learn. (ICML)}, vol. 202, 2023, pp. 26\,245--26\,265.

\bibitem{salimans2022progressive}
T.~Salimans and J.~Ho, ``Progressive distillation for fast sampling of
  diffusion models,'' in \emph{Proc. Int. Conf. Learn. Represent. (ICLR)},
  2022.

\bibitem{song2023consistency}
Y.~Song, P.~Dhariwal, M.~Chen, and I.~Sutskever, ``Consistency models,'' in
  \emph{Proc. 40th Int. Conf. Mach. Learn. (ICML)}, vol. 202, 2023, pp.
  32\,211--32\,252.

\bibitem{geng2025meanflow}
Z.~Geng, M.~Deng, X.~Bai, J.~Z. Kolter, and K.~He, ``Mean flows for one-step
  generative modeling,'' in \emph{Proc. Adv. Neural Inf. Process. Syst.
  (NeurIPS)}, vol.~38, 2025, pp. 84\,032--84\,054, doi:
  \url{10.52202/085713-2534}.

\bibitem{lv2017}
K.~Lv, S.~Jiang, and J.~Li, ``Learning gradient descent: Better generalization
  and longer horizons,'' in \emph{Proc. 34th Int. Conf. Mach. Learn. (ICML)},
  vol.~70, 2017, pp. 2247--2255.

\bibitem{metz2019}
L.~Metz, N.~Maheswaranathan, J.~Nixon, D.~Freeman, and J.~Sohl-Dickstein,
  ``Understanding and correcting pathologies in the training of learned
  optimizers,'' in \emph{Proc. 36th Int. Conf. Mach. Learn. (ICML)}, vol.~97,
  2019, pp. 4556--4565.

\bibitem{press2022alibi}
O.~Press, N.~A. Smith, and M.~Lewis, ``Train short, test long: Attention with
  linear biases enables input length extrapolation,'' in \emph{Proc. Int. Conf.
  Learn. Represent. (ICLR)}, 2022.

\bibitem{jin2024selfextend}
H.~Jin \emph{et~al.}, ``{LLM} maybe {LongLM}: {SelfExtend} {LLM} context window
  without tuning,'' in \emph{Proc. 41st Int. Conf. Mach. Learn. (ICML)}, vol.
  235, 2024, pp. 22\,099--22\,114.

\bibitem{han2024lminfinite}
C.~Han \emph{et~al.}, ``{LM-Infinite}: Zero-shot extreme length generalization
  for large language models,'' in \emph{Proc. Conf. North Amer. Chapter Assoc.
  Comput. Linguistics: Human Lang. Technol. (NAACL-HLT)}, vol.~1, 2024, pp.
  3991--4008, doi: \url{10.18653/v1/2024.naacl-long.222}.

\bibitem{convnextv2_2023}
S.~Woo \emph{et~al.}, ``{ConvNeXt V2}: Co-designing and scaling {ConvNets} with
  masked autoencoders,'' in \emph{Proc. IEEE/CVF Conf. Comput. Vis. Pattern
  Recognit. (CVPR)}, 2023, pp. 16\,133--16\,142, doi:
  \url{10.1109/CVPR52729.2023.01548}.

\bibitem{fpn_2017}
T.-Y. Lin, P.~Doll{\'a}r, R.~Girshick, K.~He, B.~Hariharan, and S.~Belongie,
  ``Feature pyramid networks for object detection,'' in \emph{Proc. IEEE Conf.
  Comput. Vis. Pattern Recognit. (CVPR)}, 2017, pp. 936--944, doi:
  \url{10.1109/CVPR.2017.106}.

\bibitem{spade_2019}
T.~Park, M.-Y. Liu, T.-C. Wang, and J.-Y. Zhu, ``Semantic image synthesis with
  spatially-adaptive normalization,'' in \emph{Proc. IEEE/CVF Conf. Comput.
  Vis. Pattern Recognit. (CVPR)}, 2019, pp. 2332--2341, doi:
  \url{10.1109/CVPR.2019.00244}.

\bibitem{div2k2017}
E.~Agustsson and R.~Timofte, ``{NTIRE} 2017 challenge on single image
  super-resolution: Dataset and study,'' in \emph{Proc. IEEE Conf. Comput. Vis.
  Pattern Recognit. Workshops (CVPRW)}, 2017, pp. 1122--1131, doi:
  \url{10.1109/CVPRW.2017.150}.

\bibitem{kodak1999}
{Eastman Kodak Company}, ``Kodak Lossless True Color Image Suite,'' PNG
  version hosted by R.~Franzen. [Online]. Available: \url{https://r0k.us/graphics/kodak/}.

\bibitem{clic2022}
{CLIC}, ``Workshop and challenge on learned image compression ({CLIC}) 2022,''
  2022.

\bibitem{tecnick2014}
N.~Asuni and A.~Giachetti, ``{TESTIMAGES}: A large-scale archive for testing
  visual devices and basic image processing algorithms,'' in \emph{Proc. Smart
  Tools Apps Graph. Eurographics Italian Chapter Conf. (STAG)}, 2014, pp.
  63--70, doi: \url{10.2312/stag.20141242}.

\bibitem{msssim2003}
Z.~Wang, E.~P. Simoncelli, and A.~C. Bovik, ``Multiscale structural similarity
  for image quality assessment,'' in \emph{Proc. 37th Asilomar Conf. Signals,
  Syst., Comput.}, vol.~2, 2003, pp. 1398--1402, doi:
  \url{10.1109/ACSSC.2003.1292216}.

\bibitem{lpips2018}
R.~Zhang, P.~Isola, A.~A. Efros, E.~Shechtman, and O.~Wang, ``The unreasonable
  effectiveness of deep features as a perceptual metric,'' in \emph{Proc.
  IEEE/CVF Conf. Comput. Vis. Pattern Recognit. (CVPR)}, 2018, pp. 586--595,
  doi: \url{10.1109/CVPR.2018.00068}.

\bibitem{pytorch2019}
A.~Paszke \emph{et~al.}, ``{PyTorch}: An imperative style, high-performance
  deep learning library,'' in \emph{Proc. Adv. Neural Inf. Process. Syst.
  (NeurIPS)}, vol.~32, 2019, pp. 8024--8035.

\bibitem{adamw2019}
I.~Loshchilov and F.~Hutter, ``Decoupled weight decay regularization,'' in
  \emph{Proc. Int. Conf. Learn. Represent. (ICLR)}, 2019.

\end{thebibliography}
\end{document}